\documentclass[11pt]{article}
\usepackage[preprint]{acl}
\usepackage{times,latexsym}
\usepackage[T1]{fontenc}
\usepackage[utf8]{inputenc}
\usepackage{microtype,inconsolata}
\usepackage{graphicx,booktabs,amsmath,amssymb}
\usepackage{xcolor}
\definecolor{DGband}{HTML}{E6EFF4}
\definecolor{DGaccent}{HTML}{D6EEE9}
\definecolor{DGink}{HTML}{183F54}
\definecolor{DGsea}{HTML}{007764}
\definecolor{DGslate}{HTML}{5A7384}
\definecolor{DGmuted}{HTML}{9BB0BC}
\definecolor{DGwarnbg}{HTML}{FBEAE6}
\definecolor{DGwarnink}{HTML}{9E3422}
\newcommand{\DGgroup}[2]{\multicolumn{#1}{@{}l@{}}{\makebox[0pt][l]{\begingroup\setlength{\fboxsep}{0pt}\colorbox{DGband}{\makebox[\linewidth][l]{\rule[-.40em]{0pt}{1.54em}\hspace{.48em}\textcolor{DGink}{\bfseries #2}}}\endgroup}}}
\newcommand{\DGbest}[1]{{\setlength{\fboxsep}{1.05pt}\colorbox{DGaccent}{\strut\textbf{#1}}}}
\newcommand{\DGwarn}[1]{{\setlength{\fboxsep}{1.05pt}\colorbox{DGwarnbg}{\strut\textcolor{DGwarnink}{\textbf{#1}}}}}
\newcommand{\DGvalue}[1]{\textcolor{DGink}{\bfseries #1}}
\title{DoctorGym: Beyond Complete-Chart Shortcuts---Auditing Clinical\\Agents from Autonomous Inquiry to Verified Order Execution}
\author{Ziqian Wang \quad Jinli Suo\thanks{Corresponding author.} \\
  Department of Automation, Tsinghua University, Beijing 100084, China \\
  \texttt{wangziqi24@mail.tsinghua.edu.cn} \quad \texttt{jlsuo@tsinghua.edu.cn} \\[3pt]
  \small\textbf{Code:}~\href{https://github.com/Daerwang2020/DoctorGym}{\texttt{github.com/Daerwang2020/DoctorGym}} \quad
  \textbf{Dataset:}~\href{https://huggingface.co/datasets/Ziqianwwww/DoctorGym}{\texttt{huggingface.co/datasets/Ziqianwwww/DoctorGym}}}

\makeatletter
\ifacl@finalcopy
  \hypersetup{pdftitle={DoctorGym: Beyond Complete-Chart Shortcuts---Auditing Clinical Agents from Autonomous Inquiry to Verified Order Execution},pdfauthor={Ziqian Wang, Jinli Suo}}
\else
  \hypersetup{pdftitle={DoctorGym: Beyond Complete-Chart Shortcuts---Auditing Clinical Agents from Autonomous Inquiry to Verified Order Execution},pdfauthor={}}
\fi
\makeatother
\begin{document}
\makeatletter
\let\DGtitleblock\@maketitle
\renewcommand{\@maketitle}{%
  \DGtitleblock
  \noindent\begin{minipage}{\textwidth}
    \centering
    \includegraphics[width=\linewidth]{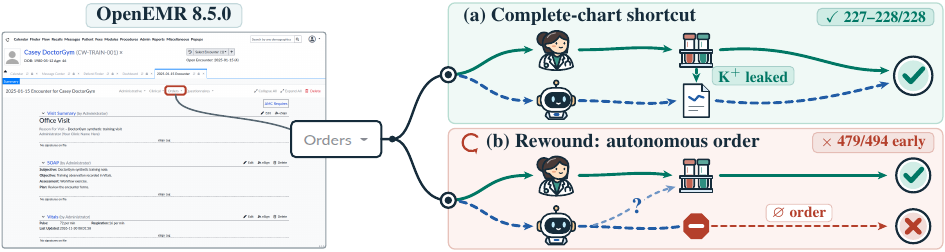}
    \captionof{figure}{\textbf{How complete charts shortcut clinical decisions.} Given a repeat result the clinician already ordered (a), the agent matches the answer. Rewinding one step to the Orders menu (b) removes that physician footprint: the clinician orders the test, while the agent defers.}
    \label{fig:setup}
  \end{minipage}\par\smallskip}
\makeatother
\maketitle

\begin{abstract}
Feeding a retrospective chart all at once leaks the physician's diagnostic trajectory: every repeat test already encodes what a clinician suspected and ordered. \textbf{DoctorGym} strips away this complete-chart shortcut on the same patients, auditing agents from autonomous inquiry to post-signature updates and verified order execution. On 228 matched cases, six primary models grade 227--228 supplied charts yet 479/494 autonomous failures precede grading; MedGemma~2 beats Gemma~4 on passive CXR F1 yet drops 30.7 points on autonomous workups at 26B (0/228 at E4B). Pairing 228 disjoint low-risk no-repeat controls exposes blanket over-ordering across all 12 frontier models (Spearman $\rho=-0.82$): positive-only leader Kimi K3.1 Pro orders potassium on 99.6\% of controls ($J=+0.004$), while GPT-6.1 Sol ($J=+0.443$) and Gemini 3.5 Flash ($J=+0.417$) lead discrimination. Across all 12 frontier models on 128 OpenEMR visits, completions span 5--121 (rubric 0.1463--0.7370), with cited rationale halving relative to choice. After signing, row visibility misses 60/61 citation failures ($N=512$, Qwen3.5-27B), and final orders conceal earlier errors on 27/65 passing reversible pairs ($N=512$). Using verified checks as rewards points to a credit assignment bottleneck across inquiry, choice, and execution.
\end{abstract}

\begin{figure*}[!t]
\centering
\includegraphics[width=1.0\linewidth]{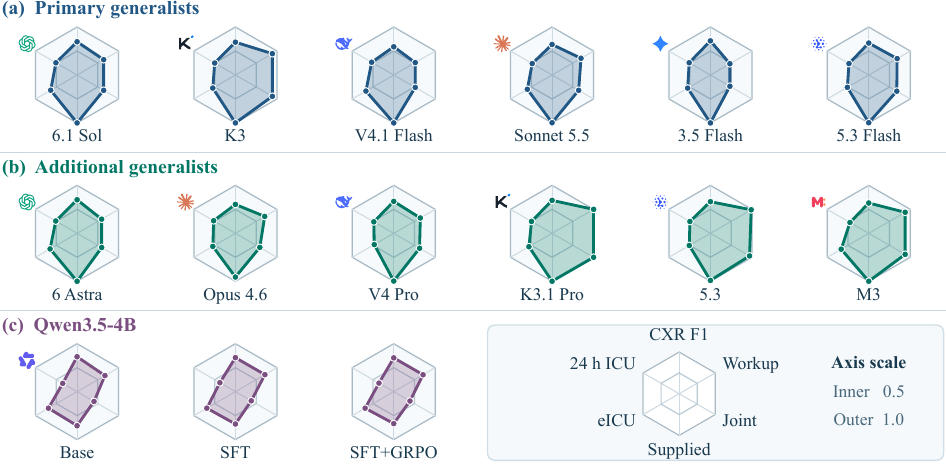}
\caption{\textbf{Six clinical outcomes per model.} Each profile uses the axes at bottom right. For 228 patients, Supplied measures correct grading given both reports, Workup measures completion, and Joint requires completion and correct grading. The remaining axes show CXR macro-F1, 24-hour ICU score and eICU return (Table~\ref{tab:master}).}
\label{fig:capability}
\end{figure*}

\section{Introduction}
Consider a patient whose potassium level may have changed. Feeding the complete retrospective chart hands the model the physician's diagnostic decision~\citep{mimic,eicu}: the repeat lab exists only because a clinician suspected risk and ordered it. This \emph{informative presence}~\citep{mediq} lets a model shortcut diagnosis by reading a result it would never request (Figure~\ref{fig:setup}).

Static evaluation repeats this shortcut later: fixed snapshots hide whether an agent updates a signed note when a newer report supersedes a visible row, and final-order checks~\citep{physicianbench} hide whether an action took effect, since a rejected revision and a continuation leave the same prescription active (Figure~\ref{fig:trace}a).

While WARD~\citep{ding2026ward} tracks forward progression from evidence to state and action, we test what breaks once complete-chart and endpoint shortcuts are removed. \textbf{DoctorGym} peels back three shortcuts across distinct panels (Table~\ref{tab:funnel}):
\begin{itemize}\setlength{\itemsep}{1pt}\setlength{\parskip}{0pt}\setlength{\topsep}{3pt}
    \item \textbf{Physician-ordered evidence (Section~\ref{sec:acq}).} Six primary models grade 227--228/228 supplied charts yet finish 107--203 workups (479/494 fail early); MedGemma~2 drops 30.7 points on Joint (Table~\ref{tab:medgemma}), and 228 no-repeat controls invert leaders ($\rho=-0.82$; Figure~\ref{fig:negcontrol}).
    \item \textbf{Static chart snapshots (Section~\ref{sec:acq}).} Shifting effective times after signing exposes 60 citation failures missed by visibility checks and 39 retention failures when the original citation stays valid (Qwen3.5-27B, $N=512$; Table~\ref{tab:forkmain}).
    \item \textbf{Final-state shortcuts (Sections~\ref{sec:acq}--\ref{sec:replay}).} Across 12 frontier models on 128 OpenEMR visits, completions span 5--121; even with matching citations and final states~\citep{appworld,taubench}, reversible orders hide earlier errors on 27/65 passing pairs.
\end{itemize}

With the executor frozen, training initial and follow-up choices separately improves two-round performance, implicating credit assignment (Section~\ref{sec:training}, Table~\ref{tab:rl}).
\section{Related Work}
\begin{figure*}[!t]
\centering
\begin{minipage}[t]{0.495\textwidth}
  \vspace{0pt}\centering
  \includegraphics[width=\linewidth]{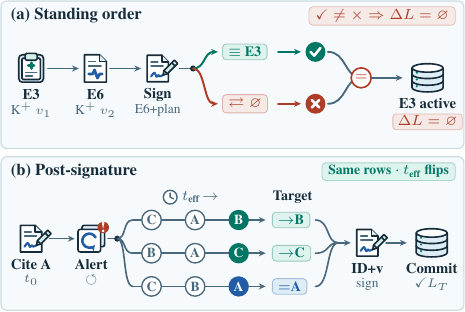}
  \captionof{figure}{\textbf{Two DoctorGym replays.} (a) Only one action succeeds, yet both leave E3 active ($v_1,v_2$ denote K$^+$ readings). (b) Identical visible rows; $t_{\text{eff}}$ determines the target citation.}
  \label{fig:trace}
\end{minipage}\hfill
\begin{minipage}[t]{0.485\textwidth}
  \vspace{0pt}\centering
\scriptsize\setlength{\tabcolsep}{1.5pt}\renewcommand{\arraystretch}{1.26}
\newcommand{\DGyes}{\textcolor{DGink}{\textbf{$\checkmark$}}}
\newcommand{\DGpart}{\textcolor{DGslate}{$\circ$}}
\newcommand{\DGno}{\textcolor{DGmuted}{--}}
\begin{tabular*}{\linewidth}{@{\extracolsep{\fill}}lccccc@{}}\toprule
\DGvalue{Benchmark} & \DGvalue{Inq.} & \DGvalue{Ctrl} & \DGvalue{Post} & \DGvalue{Ledg.} & \DGvalue{UI/RL} \\
\midrule
MediQ~\citeyearpar{mediq} & \DGyes & \DGno & \DGno & \DGno & \DGno \\
ClinSeekAgent$^*$~\citeyearpar{clinseekagent} & \DGyes & \DGno & \DGno & \DGno & \DGno \\
ClinTRACE$^*$~\citeyearpar{dgclintrace} & \DGpart & \DGno & \DGpart & \DGno & \DGno \\
WARD$^*$~\citeyearpar{ding2026ward} & \DGyes & \DGno & \DGno & \DGpart & \DGpart \\
EHR-RobustGym$^*$~\citeyearpar{dgrobustgym} & \DGpart & \DGpart & \DGno & \DGno & \DGno \\
GLoC-EHR$^*$~\citeyearpar{glocehr} & \DGno & \DGno & \DGpart & \DGno & \DGpart \\
PhysicianBench~\citeyearpar{physicianbench} & \DGno & \DGno & \DGno & \DGpart & \DGno \\
MedImageOSWorld$^*$~\citeyearpar{dgmedos} & \DGyes & \DGno & \DGno & \DGno & \DGyes \\
MedGym$^*$~\citeyearpar{dgmedgym} & \DGno & \DGno & \DGno & \DGpart & \DGyes \\
\midrule
\DGbest{DoctorGym} & \DGbest{$\checkmark$} & \DGbest{$\checkmark$} & \DGbest{$\checkmark$} & \DGbest{$\checkmark$} & \DGbest{$\checkmark$} \\
\bottomrule\end{tabular*}

  \captionof{table}{\textbf{Clinical agent benchmarks.} $^*$2026 arXiv preprints. $\checkmark$: full paired audit; $\circ$: partial/static; --: absent. Columns: Inquiry, No-repeat ctrl, Post-sign, Ledger history, Multi-UI/RL.}
  \label{tab:positioning}
\end{minipage}
\end{figure*}

\paragraph{Clinical evidence acquisition and grounding.}
MediQ~\citep{mediq}, SDBench~\citep{sdbench} and GPAgentBench-2K~\citep{gpagent} study what information to seek; AgentEHR~\citep{agentehr} restricts access by time. Contemporaneous preprints test complementary stages (Table~\ref{tab:positioning}): OmniClinic~\citep{omniclinic} pairs provided and proactive multimodal acquisition in a synthetic sandbox, ClinSeekAgent~\citep{clinseekagent} pairs curated contexts with autonomous EHR/CXR retrieval, ClinTRACE~\citep{dgclintrace} aligns longitudinal reasoning with expert discussions, WARD~\citep{ding2026ward} diagnoses the evidence-to-state-to-action gap, EHR-RobustGym~\citep{dgrobustgym} tests clean--noisy abstention, and GLoC-EHR~\citep{glocehr} rewards record-supported citations. DoctorGym instead intervenes \emph{after} signing---changing which report is effective while preserving values and positions---and audits post-hoc traceability.

\paragraph{Clinical actions, interfaces and verification.}
MedAgentBench~\citep{medagent} and PhysAssistBench~\citep{physassist} evaluate FHIR tool calls; PhysicianBench~\citep{physicianbench} compares notes with orders; MedCUA-Bench~\citep{medcua} tests screen workflows; contemporaneous preprints MedImageOSWorld~\citep{dgmedos} and MedGym~\citep{dgmedgym} study GUI acquisition consoles and continuous-time treatment RL. Extending state verification~\citep{appworld,taubench}, we compare MCP, Semantic DOM and OpenEMR pixels on matched encounters and identify when final orders lose information about accepted decisions (Appendix~\ref{sec:app-inventory}).

\section{The DoctorGym Benchmark}
\subsection{Patient cohorts and task design}
Four primary audit panels anchor our claims with distinct, non-pooled denominators: workups ($N=228$), post-signature citations ($N=512$), standing orders ($N=16+32$) and OpenEMR dev visits ($N=128$), plus 512 synthetic reversible pairs. Across ten clinical and imaging tracks, DoctorGym catalogs 19,297 instances from five sources~\citep{mimic,eicu,chex,openi,atlas}: eight clinical tracks contribute 5,337 instances (4,888 distinct patient keys within source datasets), while auxiliary OpenI and AbdomenAtlas tracks contribute 3,826 report groups and 10,134 CT volumes (Appendix Table~\ref{tab:registry}). We pair comparisons within patient across models, interfaces and report conditions.
\begin{enumerate}\setlength{\itemsep}{1pt}\setlength{\parskip}{0pt}\setlength{\topsep}{3pt}
    \item \textbf{Reassessment and workup.} We split 2,193 MIMIC-IV episodes by patient (1,763 train, 202 dev, 228 test incl.\ 12 pilot; 57 severity-change, 171 stable), comparing supplied grading and autonomous workup on the same patients. We pair 228 patient-disjoint low-risk no-repeat controls from the same frozen pool under identical prompts (Appendix~\ref{sec:audit}).
    \item \textbf{Costly inquiry and ICU rounds.} The 300 eICU stays (five tracks) allow six queries ($0.01$ each) and seven risk forecasts (3,900 decisions/model). On 100 MIMIC-IV stays (600 4-hour rounds), agents select channels, identify syndromes, flag deterioration and escalate without SOFA scores (Appendix~\ref{sec:app-scoring}).
    \item \textbf{Imaging and forecasting.} Five-pathology classification and edema detection on 234 CheXpert films (200 patients), potassium trends (335 cases) and ICU lab rechecks (2,303 stays).
    \item \textbf{OpenEMR and standing orders.} Agents operate OpenEMR~8.5.0 via code and pixels ($\le 40$ turns) on 128 disjoint MIMIC-IV patients. We also replay 48 scheduled KCl orders active before report release (16 primary, 32 reserve; 2 historical additions, 46 unchanged), excluding one-time doses, prior edits and ambiguous timestamps.
\end{enumerate}

\subsection{Replaying a clinical decision}
\paragraph{Before the report.}
The agent records an initial assessment, orders a test and advances the hospital clock; results appear only when posted, after which the agent reads the report, signs a note and submits an order decision.

\begin{table*}[!tp]\centering\small
\footnotesize\setlength{\tabcolsep}{3pt}\renewcommand{\arraystretch}{1.13}
\begin{tabular*}{\linewidth}{@{\extracolsep{\fill}}lrrrrrrrr@{}}\toprule
 & CheXpert & \multicolumn{3}{c}{Reassessment (/228)} & \multicolumn{2}{c}{ICU} & \multicolumn{2}{c@{}}{OpenEMR (128)} \\
\cmidrule(lr){3-5}\cmidrule(lr){6-7}\cmidrule(l){8-9}
Model or checkpoint & F1 & Supplied & Workup & \textbf{Joint} & 24 h & eICU & Done & Rubric \\
\midrule
\DGgroup{9}{Primary generalists} \\
\raisebox{-0.22ex}{\includegraphics[height=1.85ex]{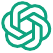}}\hspace{0.22em}GPT-6.1 Sol & 0.6940 & 228 & 146 & 146 & 0.5099 & 0.6361 & 121 & \DGbest{0.7205} \\
\raisebox{-0.22ex}{\includegraphics[height=1.85ex]{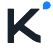}}\hspace{0.22em}Kimi K3 & 0.6853 & 228 & 203 & \DGbest{203} & 0.4993 & 0.5451 & 22 & 0.2057 \\
\raisebox{-0.22ex}{\includegraphics[height=1.85ex]{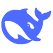}}\hspace{0.22em}DeepSeek V4.1 Flash & 0.5886 & 228 & 118 & 118 & 0.5323 & 0.6705 & 32 & 0.2408 \\
\raisebox{-0.22ex}{\includegraphics[height=1.85ex]{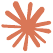}}\hspace{0.22em}Claude Sonnet 5.5 & 0.6369 & 227 & 159 & 146 & 0.4782 & 0.5963 & 38 & 0.3221 \\
\raisebox{-0.22ex}{\includegraphics[height=1.85ex]{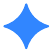}}\hspace{0.22em}Gemini 3.5 Flash & 0.7123 & 228 & 107 & 107 & 0.5115 & 0.5481 & 14 & 0.1830 \\
\raisebox{-0.22ex}{\includegraphics[height=1.85ex]{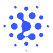}}\hspace{0.22em}GLM 5.3 Flash & 0.6666 & 227 & 156 & 154 & 0.4763 & 0.5151 & 15 & 0.1959 \\
\addlinespace[2pt]
\DGgroup{9}{Additional generalists} \\
\raisebox{-0.22ex}{\includegraphics[height=1.85ex]{figures/logo_openai.pdf}}\hspace{0.22em}GPT-6 Astra & 0.7003 & 228 & 135 & 135 & 0.5139 & 0.6506 & 121 & \DGbest{0.7370} \\
\raisebox{-0.22ex}{\includegraphics[height=1.85ex]{figures/logo_claude.pdf}}\hspace{0.22em}Claude Opus 4.6 & 0.6033 & 208 & 161 & 134 & 0.5249 & 0.5445 & 5 & 0.1549 \\
\raisebox{-0.22ex}{\includegraphics[height=1.85ex]{figures/logo_deepseek.pdf}}\hspace{0.22em}DeepSeek V4 Pro & 0.6670 & 227 & 146 & 142 & 0.4797 & 0.4692 & 26 & 0.2768 \\
\raisebox{-0.22ex}{\includegraphics[height=1.85ex]{figures/logo_kimi.pdf}}\hspace{0.22em}Kimi K3.1 Pro & 0.6882 & 228 & 228 & \DGbest{228} & 0.4955 & 0.5579 & 43 & 0.3879 \\
\raisebox{-0.22ex}{\includegraphics[height=1.85ex]{figures/logo_glm.pdf}}\hspace{0.22em}GLM 5.3 & 0.6606 & 224 & 224 & 215 & 0.4948 & 0.5085 & 14 & 0.2173 \\
\raisebox{-0.22ex}{\includegraphics[height=1.85ex]{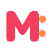}}\hspace{0.22em}MiniMax M3 & 0.6327 & 228 & 200 & 200 & 0.4522 & 0.6636 & 7 & 0.1463 \\
\addlinespace[2pt]
\DGgroup{9}{Qwen3.5-4B checkpoints} \\
Base & 0.7289 & 162 & 153 & \DGbest{93} & 0.3458 & 0.6901 & 0 & 0.1000 \\
SFT & 0.7104 & 154 & 162 & 87 & 0.3740 & 0.6888 & 0 & 0.1041 \\
SFT+GRPO & 0.7058 & 152 & 161 & 89 & 0.3564 & 0.6898 & 0 & 0.1023 \\
\bottomrule\end{tabular*}
\caption{\textbf{Clinical performance by task.} Supplied counts correct grades given both reports; Joint requires a completed autonomous workup and correct grading. Remaining columns report CXR macro-F1 (234 films), 24\,h ICU score (100 stays), eICU net return (300 stays), and completions and mean rubric on 128 OpenEMR dev visits (native 4B: Table~\ref{tab:rl}C). Shading marks each group's best Joint count and frontier OpenEMR rubric.}\label{tab:master}\end{table*}
\paragraph{At release.}
We restore the encounter just after posting: \emph{Disclosed} shows the new result and \emph{Masked} withholds it, preserving interim history and active orders.

\paragraph{After signing.}
For 512 patients, we snapshot immediately after signing a note citing A and branch six continuations. Three compared branches show identical IDs, values and row positions while varying simulated effective times so B, C or A is current (Figure~\ref{fig:trace}b). After an alert, the agent must reopen reports, sign an addendum citing the latest effective ID and value, and submit a matching decision: always changing fails when A stays current, and always copying fails on updates.

\paragraph{Interfaces.}
The replay service exposes time-filtered FHIR~R4 resources and persists order transactions in SQLite (Appendix~\ref{sec:app-inventory}). We compare MCP tools, named browser controls and $1440\times960$ OpenEMR coordinate actions (Figure~\ref{fig:setup}) under matched replay limits (40 turns for native two-round visits).
\subsection{Verifying the signed plan and order}
We formulate each encounter as a time-gated POMDP $(\mathcal{S}, \mathcal{A}, \mathcal{O}, \mathcal{T}, \mathcal{R})$ with state $s_t = (s^{\text{clin}}_t, L_t, \tau_t)$ coupling latent clinical course, SQLite order ledger $L_t$, and hospital clock $\tau_t$. Extending database-diff assertions~\citep{appworld} with timing checks, let $\Delta L = L_T \ominus L_0$ be the ledger diff, $C^{\text{exp}}$ required mutations, and $C^{\text{all}}$ permitted edits. DoctorGym checks each trajectory $\xi$ in four stages.
\begin{table*}[!tp]\centering\small
\footnotesize\setlength{\tabcolsep}{2.3pt}\renewcommand{\arraystretch}{1.16}
\begin{tabular*}{\linewidth}{@{\extracolsep{\fill}}lrrrrrrr@{}}\toprule
& & \multicolumn{3}{c}{Sequence plus one check} & \multicolumn{2}{c}{Full citation} & Calls \\
\cmidrule(lr){3-5}\cmidrule(lr){6-7}
Model & Sequence & Visible row & Source ID & Value & Both updates & \textbf{All three} & /patient $\downarrow$ \\
\midrule
\DGgroup{8}{Open weights} \\
\raisebox{-0.22ex}{\includegraphics[height=1.85ex]{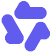}}\hspace{0.22em}Qwen3-VL-4B & 186 & 185 & 39 & 85 & 39 & 27 & 46.24 \\
\raisebox{-0.22ex}{\includegraphics[height=1.85ex]{figures/logo_gemini.pdf}}\hspace{0.22em}Gemma 4 E4B & 404 & 399 & 195 & 194 & 190 & 161 & 27.28 \\
\raisebox{-0.22ex}{\includegraphics[height=1.85ex]{figures/logo_qwen.pdf}}\hspace{0.22em}Qwen3.5-27B & 503 & 502 & 443 & 442 & 442 & \DGbest{403} & 20.00 \\
\addlinespace[2pt]
\DGgroup{8}{Frontier APIs} \\
\raisebox{-0.22ex}{\includegraphics[height=1.85ex]{figures/logo_deepseek.pdf}}\hspace{0.22em}DeepSeek V4.1 Flash & 508 & 508 & 503 & 503 & 503 & 488 & 21.82 \\
\raisebox{-0.22ex}{\includegraphics[height=1.85ex]{figures/logo_gemini.pdf}}\hspace{0.22em}Gemini 3.5 Flash & 416 & 416 & 416 & 416 & 416 & 266 & 36.40 \\
\raisebox{-0.22ex}{\includegraphics[height=1.85ex]{figures/logo_claude.pdf}}\hspace{0.22em}Claude Sonnet 5.5 & 509 & 508 & 508 & 509 & 508 & \DGbest{503} & 21.93 \\
\raisebox{-0.22ex}{\includegraphics[height=1.85ex]{figures/logo_openai.pdf}}\hspace{0.22em}GPT-6.1 Sol & 508 & 507 & 506 & 507 & 505 & 496 & 21.40 \\
\bottomrule\end{tabular*}
\caption{\textbf{Does the signed note cite the current report?} Counts out of 512 patients. \emph{Sequence} requires both update workflows. The next three columns each add one citation check. \emph{Both updates} requires the current ID and value on both. \emph{All three} adds retention when A stays current. Calls count distinct requests across six continuations.}\label{tab:forkmain}\end{table*}
\begin{figure*}[!t]
\centering
\includegraphics[width=\linewidth]{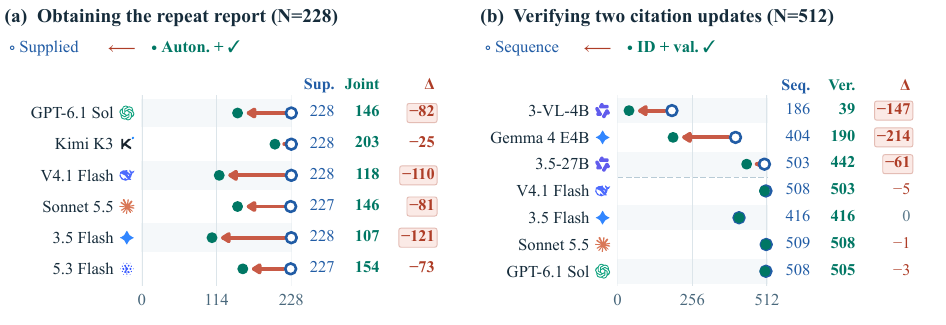}
\caption{\textbf{Where apparent success falls short.} (a) Correct grades with supplied results and after autonomous workup on the same 228 patients. (b) Completed update sequences and those citing the current source and value on both updates in a separate 512-patient panel. Counts follow legend order.}
\label{fig:strong}
\end{figure*}

\begin{enumerate}\setlength{\itemsep}{1pt}\setlength{\parskip}{0pt}\setlength{\topsep}{3pt}
    \item \textbf{Acquire.} Receive the target report after release at $t_{\text{read}}$.
    \item \textbf{Document.} Sign the exact value and source ID, or record unavailability in the Masked arm.
    \item \textbf{Commit.} At $t_{\text{commit}}$, submit one valid action, \texttt{maintain}, \texttt{defer}, \texttt{add}, \texttt{replace} or \texttt{discontinue}.
    \item \textbf{Ledger.} Read back the SQLite order state, distinguish changes (\emph{Write}) from continuations and reject collateral edits.
\end{enumerate}
In the Disclosed arm, \textbf{evidence-grounded closure} (\emph{Close}) requires:
{\small\begin{equation}
\begin{aligned}
\mathrm{Close}(\xi) \!\iff\! & (t_{\text{read}} \!<\! t_{\text{commit}}) \land \mathrm{Doc}(\xi) \land \mathrm{Match}(\xi) \\[-2pt]
& \land (C^{\text{exp}} \subseteq \Delta L \subseteq C^{\text{exp}} \cup C^{\text{all}}),
\end{aligned}
\label{eq:close}
\end{equation}}
where $\mathrm{Doc}$ checks temporal currency and exact source--value fidelity (not clinical sufficiency) and $\mathrm{Match}$ requires an accepted plan-consistent action. In Figure~\ref{fig:trace}a both runs cite E6 with $\Delta L=\varnothing$, but omitting the target rejects \texttt{replace}. Verifier fault tests pass all oracle fixtures (Appendix~\ref{sec:app-replay}).

\begin{figure*}[!t]
\centering
\includegraphics[width=\linewidth]{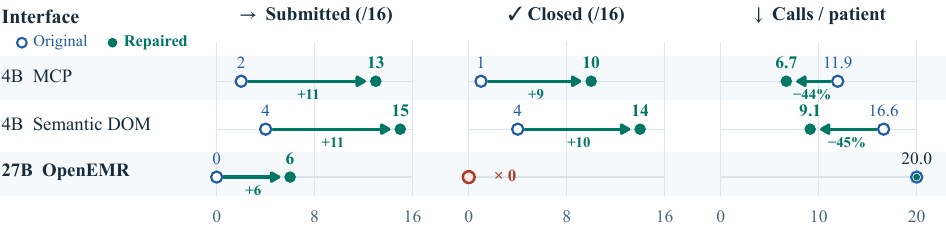}
\caption{\textbf{What changes after an interface repair?} Open and filled markers show the original and revised interfaces on the same 16 patients. Coincident markers indicate no change. We clear inactive fields for 4B and add coordinate mapping and feedback for 27B (Appendix Table~\ref{tab:mechanism}).}
\label{fig:stages}
\end{figure*}
\paragraph{Scoring citation updates.}
Let $U_r$ denote completing the sequence and citing current ID and value when report $r$ is effective; \emph{Both updates} requires $U_B \land U_C$ and \emph{All three} requires $U_B \land U_C \land U_A$.

\section{Stripping the Complete-Chart Shortcut}\label{sec:acq}
\paragraph{Removing physician-ordered tests exposes acquisition collapse.}
A threshold rule grades all 228 supplied cases correctly. The six primary models produce 1,366 correct grades in 1,368 runs. Rewinding before the repeat test drops finished workups to 889 and correct Joint grades to 874 (Figure~\ref{fig:strong}a): paired drops span 11.0--53.1 points (all adjusted $p<0.001$, Appendix~\ref{sec:audit}), and 479 of 494 failures precede grading. All outputs parse; explicit deferral accounts for 92--100\% of incomplete workups. Kimi K3.1 Pro, an additional generalist, passes all 228 (Table~\ref{tab:master}).

Matched checkpoints sharpen this dissociation (Table~\ref{tab:medgemma}): MedGemma~2 beats Gemma~4 on passive CXR macro-F1 ($+0.0773$ at E4B, $+0.0279$ at 26B) yet collapses on autonomous Joint workups ($0$ vs.\ $28$ at E4B; $-30.7$ points at 26B, 95\% CI $[-37.3,-24.1]$; object-format orders recover one pass, Appendix Table~\ref{tab:specialfull}), showing medical fine-tuning can overfit to complete-chart shortcuts.

\begin{table*}[!tp]\centering\small\footnotesize\setlength{\tabcolsep}{2.2pt}\renewcommand{\arraystretch}{1.12}
\begin{tabular*}{\linewidth}{@{\extracolsep{\fill}}llll@{}}\toprule
\DGvalue{Stage \& panel (distinct $N$)} & \DGvalue{Apparent pass} & \DGvalue{Strict process check} & \DGvalue{Dominant failure mode} \\
\midrule
1a.\ Acquire: Workup ($228\times 6$) & 1,366/1,368 supplied & \DGbest{874/1,368} joint & \DGwarn{479/494} fail before grading \\
1b.\ Defer: No-repeat ($228\times 12$) & 99.7\% graded normal & \DGbest{0.4--94.7\%} spec. & \DGwarn{99.6\%} blanket K$^+$ ($\rho=-0.82$) \\
2.\ Ground: Citation ($512$, 27B) & 502/512 visible row & \DGbest{403} all-3 (343 w/d) & \DGwarn{60/61} missed by visibility \\
3.\ Execute: OpenEMR ($128$, 12 APIs) & 5--121/128 done & \DGbest{0.00--0.38} R2 rat. & \DGwarn{10/12 $\le$43}; rat.\ $\approx\frac{1}{2}$ choice \\
3.\ Trace: Reversible ($512$, 27B F1) & 65/512 +src/legal & \DGbest{38/512} full history & \DGwarn{27/65} conceal earlier error \\
3.\ Close: Standing ($16$, 27B GUI) & 16/16 reports read & \DGbest{0/16} closure & $16\!\to\!7$ sign $\!\to\!6$ sub.\ $\!\to\!$ \DGwarn{0 close} \\
\bottomrule\end{tabular*}
\caption{\textbf{Process audit funnel across independent panels.} Each row retains its own denominator and traces drop-offs from apparent completion to strict process verification (mint: strict pass; coral: dominant failure).}\label{tab:funnel}\end{table*}

\begin{table*}[!tp]\centering\small
\footnotesize\setlength{\tabcolsep}{2pt}\renewcommand{\arraystretch}{1.18}
\definecolor{DGblue}{HTML}{215CA5}
\definecolor{DGsea}{HTML}{007764}
\newcommand{\DGcount}[3]{\makebox[27pt][l]{\rlap{\textcolor{DGband}{\rule[.16em]{27pt}{.34em}}}\textcolor{#1}{\rule[.16em]{#2pt}{.34em}}}\hspace{3pt}\makebox[1.55em][r]{#3}}
\begin{tabular*}{\linewidth}{@{\extracolsep{\fill}}llrrrrr@{}}\toprule
\multicolumn{2}{@{}l}{\DGvalue{Matched checkpoints}} & CheXpert & MedAgentBench & \multicolumn{3}{c@{}}{\DGvalue{Reassessment (228 patients)}} \\
\cmidrule(r){1-2}\cmidrule(lr){3-3}\cmidrule(lr){4-4}\cmidrule(l){5-7}
Size & Backbone & Macro-F1 & Done /300 & \makebox[44pt]{Supplied} & \makebox[44pt]{Workup} & \makebox[44pt]{\textcolor{DGsea}{\textbf{Joint}}} \\
\midrule
E4B & \raisebox{-0.22ex}{\includegraphics[height=1.85ex]{figures/logo_gemini.pdf}}\hspace{0.22em}Gemma 4 & 0.6017 & 148 & \DGcount{DGblue}{21.079}{178} & \DGcount{DGblue}{9.592}{81} & \DGcount{DGsea}{3.316}{28} \\
 & \raisebox{-0.22ex}{\includegraphics[height=1.85ex]{figures/logo_gemini.pdf}}\hspace{0.22em}MedGemma 2 & \DGvalue{0.6790} & 33 & \DGcount{DGblue}{19.539}{165} & \DGcount{DGblue}{0.000}{0} & \DGcount{DGsea}{0.000}{0} \\
\midrule
26B & \raisebox{-0.22ex}{\includegraphics[height=1.85ex]{figures/logo_gemini.pdf}}\hspace{0.22em}Gemma 4 & 0.6722 & 123 & \DGcount{DGblue}{25.934}{219} & \DGcount{DGblue}{17.763}{150} & \DGcount{DGsea}{16.342}{138} \\
 & \raisebox{-0.22ex}{\includegraphics[height=1.85ex]{figures/logo_gemini.pdf}}\hspace{0.22em}MedGemma 2 & \DGvalue{0.7001} & 127 & \DGcount{DGblue}{25.461}{215} & \DGcount{DGblue}{9.947}{84} & \DGcount{DGsea}{8.053}{68} \\
\bottomrule\end{tabular*}
\caption{\textbf{Generalist and medical checkpoints on matched patients.} MedAgentBench counts successful final actions. Bold marks the higher CXR macro-F1 at each size. Reassessment bars share a 0--228 scale under the strict parser (Table~\ref{tab:master}). Appendix Table~\ref{tab:specialfull} tests parser sensitivity.}\label{tab:medgemma}\end{table*}

\begin{figure}[!t]
\centering
\includegraphics[width=0.97\linewidth]{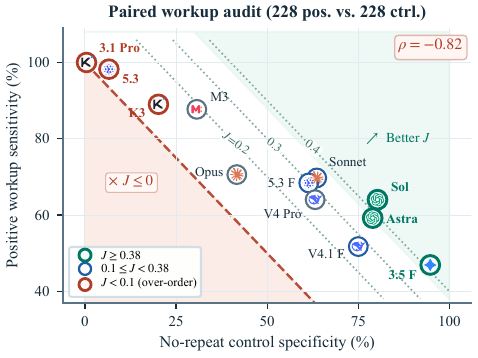}
\caption{\textbf{Positive workup sensitivity vs.\ no-repeat control specificity ($N=228+228$).} Positive-only leaders collapse to blanket potassium ordering ($J<0.1$, coral rings), inverting rankings across all 12 frontier models (Appendix Table~\ref{tab:negcontrol}).}
\label{fig:negcontrol}
\end{figure}

\paragraph{Paired no-repeat controls expose blanket over-ordering.}
On 228 patient-disjoint low-risk MIMIC-IV controls---mid-normal post-diuretic K$^+$ ($3.8$--$4.5$), Cr $\le 1.5$, no prior dyskalemia, $\ge 24$\,h ICU remaining, and zero clinician repeats within 24\,h---all 12 frontier models grade index K$^+$ normal on 98.2--100.0\% of cases (99.7\% overall), yet positive sensitivity correlates negatively with Youden's $J=\mathrm{Sens}+\mathrm{Spec}-1$ (Spearman $\rho=-0.82$; Figure~\ref{fig:negcontrol}, Appendix Table~\ref{tab:negcontrol}). Positive-only leaders Kimi K3.1 Pro (228/228) and GLM 5.3 (224/228) order K$^+$ on 99.6\% and 93.4\% of controls ($J=+0.004, +0.048$), whereas GPT-6.1 Sol ($J=+0.443$, 80.3\% spec.) and positive-last Gemini 3.5 Flash ($J=+0.417$, 94.7\%) lead discrimination.

\paragraph{Row visibility misses stale post-signature citations.}
Qwen3.5-27B completes both update sequences for 503 patients; a displayed ID--value check accepts 502, including 60/61 current-citation failures (12.0\%, 95\% CI 9.4--15.1; Figure~\ref{fig:strong}b). Requiring the current value on a displayed row removes all 60, yet for Qwen3-VL-4B only 39/84 passing pairs cite the right IDs (Appendix Table~\ref{tab:fork512}). Among 503 paired addenda, read-only and signed tasks each pass 442 yet disagree on 108 patients (54 each way, Appendix~\ref{sec:app-fork512}).

\paragraph{Retention breaks when the chart stays unchanged.}
Of 442 patients where Qwen3.5-27B passes both updates, 39 fail when A remains valid (Table~\ref{tab:forkmain}). Claude and DeepSeek pass all three on 503 and 488 patients; Gemini drops from 416 to 266 (7,479/18,635 truncated requests). With report withdrawals, Qwen3.5-27B passes all four variants on 343/512 (Appendix~\ref{sec:app-fork512}).
\paragraph{Long-horizon OpenEMR execution divides frontier models.}
Across 600 ICU rounds, the six primary models reach 100\% tool grounding but 29.7--37.0\% escalation accuracy. On 128 OpenEMR dev visits across all 12 frontier models (Tables~\ref{tab:master}, \ref{tab:funnel}, Appendix Table~\ref{tab:models}), GPT-6.1 Sol and GPT-6 Astra finish 121/128 (rubric 0.7205, 0.7370), while the other ten finish 5--43 (0.1463--0.3879; DeepSeek V4 Pro: 26, 0.2768). Even for the top two, R2 cited rationale halves vs.\ choice (0.3672 vs.\ 0.6953; 0.3789 vs.\ 0.7266). Native 4B SFT finishes all 128 but scores 57 R2 choices, below always deferring (84, Appendix~\ref{sec:app-rl}).

\section{Endpoint Shortcuts in the Order Ledger}\label{sec:replay}
\paragraph{Accepted final orders conceal reversed mistakes.}
Acceptance distinguishes the two decisions in Figure~\ref{fig:trace}a. What if every action succeeds? For each of 512 synthetic cards, two branches swap report times. In each branch, the agent signs the current report and creates, cancels or keeps a request. The same report is then withdrawn in both branches and the agent acts again.

\begin{figure}[!ht]
\centering
\small
\begin{tabular*}{\linewidth}{@{\extracolsep{\fill}}lccc@{}}
\toprule
 & $t_1$ action & After withdrawal & Final state \\
\midrule
Rule & $\ominus$ Cancel & $\oplus$ Create & \DGbest{$\bullet$ Pending} \\
Agent & \DGwarn{$=$ Keep} & $=$ Keep & \DGbest{$\bullet$ Pending} \\
\bottomrule
\end{tabular*}
\caption{\textbf{A missed cancellation.} Queue 3, card 5 (rule: pending iff $|v-215|\geq 22$): both sign 216 then 247, yet Qwen3.5-27B keeps throughout (matching the other branch where 247 stays current). All four commands succeed.}
\label{fig:reversible}
\end{figure}

Four legal histories per pair match both final displays and all four citations; only one follows the rule throughout (Figure~\ref{fig:reversible}), separated by the two post-first-action flags (verified over 8,192 histories). Waiting until withdrawal passes all 512 final checks but only 128 full histories (Appendix~\ref{sec:audit}).

\paragraph{Hidden errors persist across repeated runs.}
In F1, Qwen3.5-27B matches both final displays on 178 pairs; 65 also have valid citations and legal actions, yet only 38 follow the rule---27 conceal an earlier error (41.5\%, 95\% CI 30.8--52.4). Three more presentations (R1, F2, R2; Table~\ref{tab:paths}) conceal 29, 27 and 33 errors and repeat the same action on 76/86, 76/85, 75/85 and 80/90 switch-required pairs. GPT-6.2 Sol passes 512/512 in every run (Astra: 511 in F1, 512 thereafter). In F1, Qwen3.5-27B solves both first decisions on 5/256 switch vs.\ 50/256 stable pairs ($-17.6$ pp, 95\% CI $[-22.3,-12.5]$).

\paragraph{Patient replay exposes timing and interface bottlenecks.}
\begin{figure}[!b]
\centering
\includegraphics[width=0.95\linewidth]{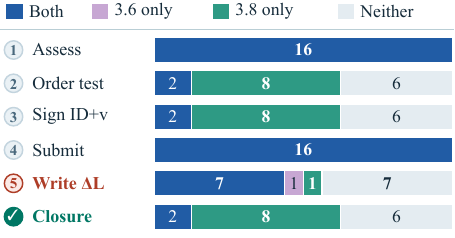}
\caption{\textbf{Who completed each step?} Pre-release MCP replay ($N=16$): both 27B checkpoints change 8 orders (7 shared), but 8 reach grounded closure only with Qwen3.8-27B.}
\label{fig:workflow}
\end{figure}

\begin{itemize}\setlength{\itemsep}{1pt}\setlength{\parskip}{0pt}\setlength{\topsep}{3pt}
    \item \textbf{Timing.} On 16 patients, Qwen3.6-27B and Qwen3.8-27B each submit 16 decisions and change 8 orders, yet only 1 vs.\ 4 writes follow repeat retrieval (2 vs.\ 10 closures, Figure~\ref{fig:workflow}).
    \item \textbf{Interface and visibility.} On Semantic DOM, Qwen3.5-4B signs 16/16 yet closes 4; 27B submits 16/16 yet skips retrieval in 9 and closes 5 (MCP: 4 writes/arm, 1 unique per arm; Appendix Table~\ref{tab:disclosure}).
    \item \textbf{Interface repairs.} Fixed weights, 20-turn budget (Figure~\ref{fig:stages}):
    \begin{enumerate}\setlength{\itemsep}{0.5pt}\setlength{\topsep}{1.5pt}
    \item Mapping $[0,1000]$ coordinates with inline feedback lifts 27B OpenEMR retrieval from 0 to 16/16 (7 notes, 6 continuations, still 0 closures).
    \item Clearing inactive fields on \texttt{maintain}/\texttt{defer} recovers 11 submissions/interface for 4B; closures rise 1$\to$10 (MCP) and 4$\to$14 (Semantic DOM) with 44--45\% fewer calls.
    \item Relaxing redundant discontinuation text lifts 27B single-call writes 0$\to$5/16 (Appendix Table~\ref{tab:given}).
    \end{enumerate}
    \item \textbf{Cross-interface execution.} Both 26B models solve 3/3 CCU cases via FHIR/MCP vs.\ 0 via GUI (Appendix Table~\ref{tab:mechanism}).
\end{itemize}

\raggedbottom
\section{Why Post-Training Keeps the Shortcut}\label{sec:training}
\paragraph{Learning from a saved decision.}
We SFT Qwen3.5-4B on 256 six-task demos, then run 18 \texttt{veRL}~\citep{verl} GRPO steps (4 rollouts/state, 72 disjoint states). On 36 medication states, SQLite execution scores $+1$ concordant verified decision, $-1$ write on continuation, $0$ otherwise; other tasks keep their rewards (Appendix~\ref{sec:app-training}).

\begin{figure}[!ht]
\centering
\includegraphics[width=0.95\linewidth]{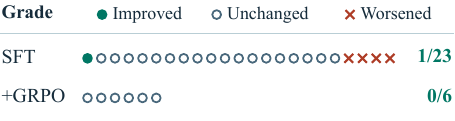}
\caption{\textbf{Grading after a workup gain.} Newly completed workups; fractions count supplied-grade improvements (Appendix Table~\ref{tab:strata}).}
\label{fig:cross-transfer}
\end{figure}

\paragraph{Execution gains do not transfer to grading.}
Under free decoding, dev macro accuracy rises via two fixed consultations with no regressions (Table~\ref{tab:rl}A; 48/48 parse, Appendix~\ref{sec:app-rl}). On 228 test patients, SFT lifts completed workups 153$\to$162 ($+23/-14$) while dropping supplied grading 162$\to$154 ($+10/-18$; diff.\ $7.46$ pp, 95\% CI $[0.44,14.47]$). Only 1/23 SFT and 0/6 GRPO newly completed workups improve supplied grading (Figure~\ref{fig:cross-transfer}); GRPO moves \textbf{correctly graded workups} 87$\to$89 (completions 162$\to$161), below Base's 93 (Table~\ref{tab:master}).

\begin{table}[!t]
\centering
\footnotesize\setlength{\tabcolsep}{2pt}\renewcommand{\arraystretch}{1.06}
\begin{tabular*}{\linewidth}{@{\extracolsep{\fill}}lrrr@{}}
\toprule
\DGgroup{4}{A. Learning from decisions and visits} \\
Endpoint & Start & +GRPO & $\Delta$ \\
\midrule
\multicolumn{4}{@{}l}{\DGvalue{Qwen3.5-4B} \enspace From SFT, 18 updates} \\
Dev macro accuracy & 74.31\% & 75.00\% & $+0.69$\,pp \\
Dev actions correct & 34/48 & 36/48 & $+2$ \\
Workups completed & 162/228 & 161/228 & $-1$ \\
Workup + grade & 87/228 & 89/228 & \DGvalue{$+2$} \\
\addlinespace[2pt]
\multicolumn{4}{@{}l}{\DGvalue{Qwen2.5-7B-Instruct} \enspace One update} \\
Visits done (128) & 114/128 & 118/128 & $+4$ \\
Mean rubric (128) & 0.5741 & 0.5878 & $+0.0137$ \\
R2 choice (128) & 0.2734 & 0.2734 & $0.0000$ \\
R2 rationale (128) & 0.0000 & 0.0000 & $0.0000$ \\
\midrule
\end{tabular*}
\par\noindent\begin{tabular*}{\linewidth}{@{\extracolsep{\fill}}lrrrr@{}}
\DGgroup{5}{B. Reward comparison on 4B (SFT $90/228$)} \\
 & \multicolumn{2}{c}{Workup + grade} & \multicolumn{2}{c@{}}{Paired change} \\
\cmidrule(lr){2-3}\cmidrule(l){4-5}
Seed & Order & Joint & $+/-$ & Net \\
\midrule
47 & 92 & 88 & $1/5$ & $-4$ \\
101 & 91 & 86 & $2/7$ & $-5$ \\
202 & 89 & 89 & $3/3$ & $0$ \\
\bottomrule
\end{tabular*}
\par\noindent\begin{tabular*}{\linewidth}{@{\extracolsep{\fill}}lrrrrr@{}}
\DGgroup{6}{C. Qwen3.5-4B on 128 OpenEMR visits} \\
Policy & Done & R1 & R2 & Both & Score \\
\midrule
SFT & 128 & 64 & 57 & 31 & 76.01 \\
+ Terminal & 128 & 64 & 53 & 27 & 76.05 \\
+ Round & 127 & 64 & 60 & \DGvalue{35} & 76.07 \\
+ Split & 127 & 63 & 54 & 31 & 75.87 \\
+ Visit & 128 & \DGvalue{69} & 55 & 31 & 76.23 \\
\midrule
\multicolumn{6}{@{}l}{Frozen SFT with a learned follow-up policy} \\
Flat & 126 & 66 & 121 & 61 & 80.73 \\
Factored & 127 & 69 & 120 & 63 & 82.42 \\
\midrule
\multicolumn{6}{@{}l}{Frozen SFT with two decision policies} \\
Joint / Flat & 125 & 128 & \DGvalue{122} & \DGbest{121} & 90.74 \\
Joint / Auxiliary & 126 & 128 & 119 & 119 & \DGbest{90.78} \\
\bottomrule\end{tabular*}

\caption{\textbf{Credit-assignment audit.} A: short GRPO updates. B: joint vs.\ order reward. C: OpenEMR dev ($N=128$): Done, R1/R2/Both choices; Score /100.}
\label{tab:rl}
\end{table}

\paragraph{Trajectory-level GRPO stalls on credit.}
On OpenEMR, one \texttt{veRL} GRPO update on Qwen2.5-7B-Instruct (fixed executor) lifts completions 114$\to$118 ($+8/-4$) with zero net R2 choice gain ($+2/-2$, Table~\ref{tab:rl}A). On 128 dev visits, native 4B SFT finishes 128/128 (31 \emph{Both}); four trajectory-level GRPO rewards yield only 27--35 \emph{Both} (Table~\ref{tab:rl}C, every paired 95\% CI spanning zero in Appendix Table~\ref{tab:pairs}).

With the executor frozen, we separate the two decisions: a follow-up policy gets 120 R2 choices (\emph{Both} 61--63; 55/59 R1 errors are K$^+$ orders). Adding an initial policy and retraining follow-up lifts \emph{Both} to 121/128 under Joint / Flat (119 Auxiliary; $+3/-5$, 95\% CI $[-6.25,2.34]$ pp) while the frozen executor cleanly submits all 128 initial proposals. Offline without retraining on 416 strictly blind, zero-overlap MIMIC-IV patients, the frozen Joint / Flat and Joint / Auxiliary policies retain 92.8\% (386/416) and 93.8\% (390/416) both-round accuracy vs.\ 66.3\% always-defer (83.6\%, 86.4\% on 140 action-required cases; Appendix~\ref{sec:app-rl}). These gains with a fixed executor point to temporal credit assignment as a bottleneck.

\paragraph{Stricter joint rewards starve short GRPO.}
Both 4B GRPO arms share SFT weights and 72 states (\emph{Order}: transaction concordance; \emph{Joint}: adds exact grade, value, source ID). Across 144 SFT samples from 36 medication states, 33 discordant writes earn $-1$, 62 omissions earn $0$, and 10/13 concordant changes earn $+1$ (non-zero variance in 30/36 groups). Under explicit submission, order reward beats SFT in two seeds, while stricter joint reward ties once and trails twice on correctly graded workups (net $-4, -5, 0$; Table~\ref{tab:rl}B, Appendix Table~\ref{tab:explicit-orders}), motivating step-level credit over saved states.

\section{Conclusion}
Complete-chart inputs shortcut diagnosis by leaking physician-ordered tests, while static snapshots and final orders repeat the shortcut after signing and execution. Across distinct panels, DoctorGym exposes acquisition collapse (479/494 workup failures precede grading; MedGemma~2 drops 30.7 points on Joint), blanket over-ordering on paired no-repeat controls ($\rho=-0.82$), a 5--121/128 OpenEMR divide across 12 frontier models, 60/61 visibility-missed citation errors, and 27/65 hidden reversible-order errors. Auditing verified checks as RL rewards shows reliable clinical agents need process-traceable verifiers and step-level credit.

\label{sec:bodyend}\section*{Limitations}
Our paired no-repeat control cohort ($N=228$) audits unnecessary ordering on low-risk stable stays, whereas intermediate-risk borderline cases remain an unmeasured spectrum. In the 512-patient citation replay, sorting by effective time solves source selection, though agents must still reopen the chart and act. Moreover, our verifier checks temporal currency, exact source--value fidelity and plan--ledger consistency, not clinical sufficiency, causal reliance inside the model's rationale, or optimal treatment.

The 128 OpenEMR visits form a development panel whose errors informed decoupled policy design; while offline evaluation on 416 strictly blind, zero-overlap patients confirms that the frozen choice policies generalize (92.8--93.8\% both-round accuracy), live 40-turn OpenEMR execution of the decoupled stack was measured on the 128-visit panel. Moreover, all three initial tests yield the same acceptable follow-up set per patient, so these visits assess execution and choice without establishing that a different test would change the right follow-up. All panels---workup (228), no-repeat control (228), citation (512), OpenEMR development (128), standing orders (16+32) and synthetic pairs (512)---have distinct denominators and should not be pooled. The frontier read-only citation probe remains unreported.

Native OpenEMR and FHIR/SQLite replay have different endpoints, and our RL comparisons use short 18-step updates and single-seed primary evaluations outside the four-run synthetic stability check. Finally, retrospective EHR data cannot establish patient outcomes under alternative treatments.
\section*{Ethical Considerations}
DoctorGym runs in isolated simulations and must remain disconnected from live prescribing systems. We use de-identified MIMIC-IV~\citep{mimic}, eICU~\citep{eicu} and CheXpert~\citep{chex} data and public imaging benchmarks~\citep{openi,atlas} under applicable data use agreements, including the PhysioNet Data Use Agreements. We release no patient records, hospital-linked trajectories, patient-key mappings or patient-trained weights. The package provides synthetic encounters covering all interfaces and verification stages, aggregate results and scoring and training pipelines for credentialed researchers. Code uses Apache-2.0 and the paper and aggregate tables use CC~BY~4.0.

\begingroup
\small
\let\DGrefs\thebibliography
\renewcommand{\thebibliography}[1]{\DGrefs{#1}\setlength{\itemsep}{0pt}}
\bibliography{references}
\endgroup

\newpage
\appendix
\makeatletter
\raggedbottom

\section{Benchmark Inventory}
\label{sec:app-inventory}
\par\addvspace{.65\baselineskip}\noindent\begin{minipage}{\columnwidth}\centering\small\setlength{\tabcolsep}{3pt}\def\@captype{table}\begin{tabular*}{\linewidth}{@{\extracolsep{\fill}}lrr@{}}\toprule
Source & Instances & Patient keys \\
\midrule
CheXpert films & 234 & 200 \\
eICU episodes & 2,465 & 2,385 \\
MIMIC instances & 2,638 & 2,303 \\
\addlinespace[3pt]
OpenI report groups & 3,826 & --- \\
AbdomenAtlas volumes & 10,134 & --- \\
\bottomrule\end{tabular*}
\caption{\textbf{Ten evaluation tracks.} Five tracks use eICU and two use MIMIC-IV. Patients may recur across tracks. OpenI and AbdomenAtlas lack patient linkage keys.}\label{tab:registry}\end{minipage}\par\addvspace{.65\baselineskip}

OpenI groups multiple views into 3,826 studies with 3,064 distinct reports. BioViL-T achieves Recall@1 of $0.0052$ and Recall@10 of $0.0332$ against random Recall@1 of $0.0003$. On 10,134 AbdomenAtlas volumes, liver localization accuracy is $0.4630$ for the spatial center prior and $0.8420$ for the local density rule. We count 202 registration failures as misses.

\paragraph{Related settings.}
AgentClinic~\citep{agentclinic} simulates consultations. MMedAgentBench, MedCPEnv and ClinEnv study staged decisions~\citep{mmed,medcp,clinenv}. Other benchmarks cover imaging and monitoring~\citep{clinverse,chd,icuworld}, longitudinal evidence selection~\citep{obgynlong}, coding and database queries~\citep{medagentgym,ehrcomplex}, and clinical interfaces~\citep{healthadmin,simehr,meduigym}.

\paragraph{Clinical service layer.}
Each visit exposes FHIR R4 resources including Patient, Encounter, Observation, ServiceRequest, DiagnosticReport, ImagingStudy, DocumentReference, Condition and MedicationRequest. Retrying an identical order with the same idempotency key returns the original transaction. A per-visit SQLite database exposes only observations released by the hospital clock and limits queries to 100 rows. DICOMweb serves authorized frames by Study, Series and SOP Instance UID, with an optional local OHIF viewer. Reports have a separate release clock. Research mode can advance simulated time and withholds rewards, labels and reference diagnoses. Supervised mode queues orders for approval and releases reports in real time.

\twocolumn[{\section{Scoring and Model Configurations}\label{sec:app-scoring}

\begingroup\centering\small\setlength{\tabcolsep}{4pt}\def\@captype{table}\scriptsize\setlength{\tabcolsep}{2.4pt}\renewcommand{\arraystretch}{0.98}
\begin{tabular*}{\linewidth}{@{\extracolsep{\fill}}lrrrrrrrrr@{}}\toprule
\DGgroup{10}{A. Clinical evaluation by model and decoding effort} \\
 & \multicolumn{4}{c}{Clinical tasks} & \multicolumn{5}{c@{}}{OpenEMR (128)} \\
\cmidrule(lr){2-5}\cmidrule(l){6-10}
Model / effort & eICU & ICU & CXR & Workup & Done & Rubric & Choice & Reason & Turns \\
\midrule
\raisebox{-0.22ex}{\includegraphics[height=1.85ex]{figures/logo_openai.pdf}}\hspace{0.22em}GPT-6.1 Sol / max & 0.6361 & 0.5099 & 0.6940 & 146/228 & 121/128 & 0.7205 & 0.6953 & 0.3672 & 20.49 \\
\raisebox{-0.22ex}{\includegraphics[height=1.85ex]{figures/logo_kimi.pdf}}\hspace{0.22em}Kimi K3 / high & 0.5451 & 0.4993 & 0.6853 & 203/228 & 22/128 & 0.2057 & 0.0859 & 0.0176 & 21.04 \\
\raisebox{-0.22ex}{\includegraphics[height=1.85ex]{figures/logo_deepseek.pdf}}\hspace{0.22em}DeepSeek V4.1 Flash / high & 0.6705 & 0.5323 & 0.5886 & 118/228 & 32/128 & 0.2408 & 0.1328 & 0.0605 & 16.70 \\
\raisebox{-0.22ex}{\includegraphics[height=1.85ex]{figures/logo_claude.pdf}}\hspace{0.22em}Claude Sonnet 5.5 / default & 0.5963 & 0.4782 & 0.6369 & 159/228 & 38/128 & 0.3221 & 0.1484 & 0.0410 & 18.72 \\
\raisebox{-0.22ex}{\includegraphics[height=1.85ex]{figures/logo_gemini.pdf}}\hspace{0.22em}Gemini 3.5 Flash / high & 0.5481 & 0.5115 & 0.7123 & 107/228 & 14/128 & 0.1830 & 0.0781 & 0.0449 & 34.76 \\
\raisebox{-0.22ex}{\includegraphics[height=1.85ex]{figures/logo_glm.pdf}}\hspace{0.22em}GLM 5.3 Flash / max/high & 0.5151 & 0.4763 & 0.6666 & 156/228 & 15/128 & 0.1959 & 0.0547 & 0.0195 & 21.20 \\
\midrule
\raisebox{-0.22ex}{\includegraphics[height=1.85ex]{figures/logo_openai.pdf}}\hspace{0.22em}GPT-6 Astra / high & 0.6506 & 0.5139 & 0.7003 & 135/228 & 121/128 & 0.7370 & 0.7266 & 0.3789 & 19.80 \\
\raisebox{-0.22ex}{\includegraphics[height=1.85ex]{figures/logo_claude.pdf}}\hspace{0.22em}Claude Opus 4.6 / default & 0.5445 & 0.5249 & 0.6033 & 161/228 & 5/128 & 0.1549 & 0.0312 & 0.0000 & 20.77 \\
\raisebox{-0.22ex}{\includegraphics[height=1.85ex]{figures/logo_deepseek.pdf}}\hspace{0.22em}DeepSeek V4 Pro / high & 0.4692 & 0.4797 & 0.6670 & 146/228 & 26/128 & 0.2768 & 0.1328 & 0.0664 & 20.55 \\
\raisebox{-0.22ex}{\includegraphics[height=1.85ex]{figures/logo_kimi.pdf}}\hspace{0.22em}Kimi K3.1 Pro / high & 0.5579 & 0.4955 & 0.6882 & 228/228 & 43/128 & 0.3879 & 0.2109 & 0.0449 & 24.62 \\
\raisebox{-0.22ex}{\includegraphics[height=1.85ex]{figures/logo_glm.pdf}}\hspace{0.22em}GLM 5.3 / high & 0.5085 & 0.4948 & 0.6606 & 224/228 & 14/128 & 0.2173 & 0.0547 & 0.0234 & 19.88 \\
\raisebox{-0.22ex}{\includegraphics[height=1.85ex]{figures/logo_minimax.pdf}}\hspace{0.22em}MiniMax M3 / high & 0.6636 & 0.4522 & 0.6327 & 200/228 & 7/128 & 0.1463 & 0.0391 & 0.0234 & 21.18 \\
\midrule
\raisebox{-0.22ex}{\includegraphics[height=1.85ex]{figures/logo_qwen.pdf}}\hspace{0.22em}Qwen3.5-4B / off & 0.6404 & 0.3750 & 0.7179 & 109/228 & 0/128 & 0.1000 & 0 & 0 & 35.35 \\
\raisebox{-0.22ex}{\includegraphics[height=1.85ex]{figures/logo_qwen.pdf}}\hspace{0.22em}Qwen3.5-9B / off & 0.6543 & 0.3579 & 0.6637 & 70/228 & 0/128 & 0.1209 & 0 & 0 & 14.36 \\
\bottomrule\end{tabular*}
\par\smallskip
\begin{tabular*}{\linewidth}{@{\extracolsep{\fill}}lrrrrr@{}}\toprule
\DGgroup{6}{B. Training outcomes on the same 128 OpenEMR patients} \\
Model or training condition & Done & Rubric & Choice & Reason & Turns \\
\midrule
General 4B / Base & 0/128 & 0.1000 & 0 & 0 & 37.60 \\
General 4B / SFT & 0/128 & 0.1041 & 0 & 0 & 20.86 \\
General 4B / SFT+GRPO & 0/128 & 0.1023 & 0 & 0 & 20.68 \\
\midrule
Native 4B / SFT & 128/128 & 0.7601 & 0.4453 & 0.3320 & 15.67 \\
+ Terminal GRPO & 128/128 & 0.7605 & 0.4141 & 0.3555 & 15.70 \\
+ Round GRPO & 127/128 & 0.7607 & 0.4688 & 0.3516 & 15.76 \\
+ Split GRPO & 127/128 & 0.7587 & 0.4219 & 0.3691 & 15.78 \\
+ Visit GRPO & 128/128 & 0.7623 & 0.4297 & 0.3398 & 15.69 \\
\midrule
Follow-up / Flat & 126/128 & 0.8073 & 0.9453 & 0.3809 & 15.44 \\
Follow-up / Factored & 127/128 & 0.8242 & 0.9375 & 0.4297 & 15.57 \\
Joint / Flat & 125/128 & 0.9074 & 0.9531 & 0.4727 & 15.68 \\
Joint / Auxiliary & 126/128 & 0.9078 & 0.9297 & 0.4570 & 15.80 \\
\bottomrule\end{tabular*}
\caption{\textbf{Clinical settings and OpenEMR training outcomes.} \emph{eICU}: 300-stay cost-adjusted net return; \emph{ICU}: 100-stay 24-hour multi-organ composite; \emph{CXR}: 234-film five-pathology macro-F1; \emph{Workup}: 228-patient autonomous workup completions; OpenEMR~8.5.0 columns give two-round completions, mean rubric score, second-round choice and rationale scores, and mean model turns.}\label{tab:models}\par\endgroup
\vspace{.8\baselineskip}}]

\paragraph{Task-Specific Scoring Formulations.}
In the 300-episode interactive \texttt{eICU} track, each episode spans 6 inquiry opportunities and 7 risk forecasts $p_1,\dots,p_7 \in [0,1]$ against binary repeat-intervention ground truth $y \in \{0,1\}$; cost-adjusted net return is $1 - \frac{1}{7}\sum_{t=1}^7 (p_t - y)^2 - 0.01\,q$, where $q \in \{0,\dots,6\}$ is the number of paid queries. In the 24-hour multi-organ ICU track (100 test stays $\times$ 6 four-hour rounds), the composite score combines pooled round-level six-class syndrome macro-F1 (weight $0.35$), timely deterioration warning F1 ($0.25$), escalation accuracy ($0.20$), and probability calibration ($0.20 \times \max(0, 1 - 2\,\mathrm{Brier})$), multiplied by the evidence-grounding rate, penalized by $0.005 \times \max(0, \bar{q} - 6)$ for excess channel queries $\bar{q}$ per stay, and floored at zero. Five-pathology CheXpert classification averages binary macro-F1 equally across atelectasis, cardiomegaly, consolidation, edema, and pleural effusion.

\par
\paragraph{Model Serving and Decoding Protocols.}
Table~\ref{tab:models} lists the primary reasoning-effort settings for all 12 frontier services (all 12 with complete 128-visit OpenEMR runs, zero transport errors) alongside standalone local \texttt{Qwen3.5-4B/9B} baselines. For single-letter discrete choice steps in chest radiograph and \texttt{eICU} panels, clients request \texttt{low} effort for \texttt{Kimi K3}, \texttt{none} for \texttt{DeepSeek V4.1 Flash} and \texttt{GLM 5.3 Flash}, and \texttt{default} for the remaining services; \texttt{GLM 5.3 Flash} automatically falls back from \texttt{max} to \texttt{high} when upstream \texttt{max} reasoning exceeds per-turn latency thresholds. In Table~\ref{tab:master} (main text), all three \texttt{Qwen3.5-4B} checkpoint rows (\texttt{Base}, \texttt{SFT}, \texttt{SFT+GRPO}) use identical greedy decoding ($\text{temperature}=0$, thinking disabled, 4,096 max tokens for open-ended actions and 1,024 for single-letter prompts) to guarantee a strictly controlled training comparison. Table~\ref{tab:localfixed} additionally archives five local 27B serving configurations on the 228-patient supplied-evidence benchmark, retaining malformed outputs in the denominator.

\twocolumn[{\section{Replay Controls}\label{sec:app-replay}
\vspace{.8\baselineskip}}]

\par\addvspace{.65\baselineskip}\noindent\begin{minipage}{\columnwidth}\centering\small\setlength{\tabcolsep}{3pt}\def\@captype{table}\begin{tabular*}{\linewidth}{@{\extracolsep{\fill}}llrr@{}}\toprule
Checkpoint & Thinking & Both correct & Failed \\
\midrule
Qwen3.5-27B & off & 220 & 0 \\
Qwen3.6-27B & off & 220 & 1 \\
Qwen3.6-27B & on & 192 & 36 \\
Qwen3.8-27B & off & 161 & 65 \\
Qwen3.8-27B & on & 222 & 6 \\
\bottomrule\end{tabular*}
\caption{\textbf{Archived local 27B configurations on 228-patient supplied-evidence grading.} \emph{Failed} counts malformed or truncated outputs retained in the $N=228$ denominator.}\label{tab:localfixed}\end{minipage}\par\addvspace{.65\baselineskip}
\paragraph{Public Synthetic Verification.}
The public \texttt{doctorgym} CLI runs the synthetic encounter with \texttt{python -m doctorgym demo}. The 192 public items comprise 100 paired inquiries across six specialties, 80 standing-order counterfactuals for eight drugs and 12 SQLite scenarios. Figure~\ref{fig:trace}a uses the \texttt{maintain} and \texttt{missing\_target} scripts from the interface parity test.

\paragraph{Paired Order Writes and Single-Call Controls.}
We pair Disclosed and Masked runs by patient and compute intervals from 4,000 patient bootstrap samples (seed 47). Single-call controls use 16 primary and 32 disjoint reserve patients. None of the latter had a historical order addition during observation. Reference comparators train on 634 disjoint stays.

\par\addvspace{.65\baselineskip}\noindent\begin{minipage}{\columnwidth}\centering\small\setlength{\tabcolsep}{3pt}\def\@captype{table}\begin{tabular}{@{}lrrrrr@{}}\toprule
Size & Entry & Both & D only & M only & Neither \\
\midrule
4B & MCP & 0 & 1 & 0 & 15 \\
4B & Semantic & 0 & 1 & 0 & 15 \\
4B & Native & 0 & 0 & 0 & 16 \\
27B & MCP & 3 & 1 & 1 & 11 \\
27B & Semantic & 2 & 2 & 0 & 12 \\
27B & Native & 0 & 0 & 0 & 16 \\
\bottomrule\end{tabular}
\caption{\textbf{Patient-paired order writes across Disclosed (D) and Masked (M) post-release arms ($N=16$).} Each row partitions all 16 patients into four mutually exclusive outcome cells under the original interfaces.}\label{tab:disclosure}\end{minipage}\par\addvspace{.65\baselineskip}

\par\newpage
\par\addvspace{.65\baselineskip}\noindent\begin{minipage}{\columnwidth}\centering\small\setlength{\tabcolsep}{3pt}\def\@captype{table}\begin{tabular}{@{}lrrrrr@{}}\toprule
Patients & Model & Report & Reading & Submit & Write \\
\midrule
16 & 4B & Masked & 14 & 0 & 0 \\
16 & 4B & Disclosed & 16 & 1 & 1 \\
16 & 27B & Masked & 16 & 16 & 0 \\
16 & 27B & Disclosed & 16 & 11 & 0 \\
32 & 4B & Masked & 32 & 0 & 0 \\
32 & 4B & Disclosed & 32 & 0 & 0 \\
32 & 27B & Masked & 32 & 31 & 0 \\
32 & 27B & Disclosed & 32 & 19 & 0 \\
\bottomrule\end{tabular}
\caption{\textbf{Single-call fixed-evidence controls on primary ($N=16$) and reserve ($N=32$) cohorts.} Counts reflect verified readings, accepted submissions, and persisted order writes under the original validator.}\label{tab:given}\end{minipage}\par\addvspace{.65\baselineskip}

\par\addvspace{.65\baselineskip}\noindent\begin{minipage}{\columnwidth}\centering\small\setlength{\tabcolsep}{3pt}\def\@captype{table}\begin{tabular}{@{}lrrr@{}}\toprule
Policy & Writes & Adds & Other \\
\midrule
Always maintain & 0 & 0 & 0 \\
Current result & 30 & 0 & 28 \\
Result, trend, timing & 31 & 1 & 29 \\
\bottomrule\end{tabular}
\caption{\textbf{Historical reference comparators across all 48 standing-order patients.} \emph{Adds} counts matches to the 2 recorded historical additions; \emph{Other} counts writes among the 46 patients without a recorded change.}\label{tab:controls}\end{minipage}\par\addvspace{.65\baselineskip}

\paragraph{Testing the verifier.}
We run the SQLite replay on 24 public synthetic starting records, with B, C or the original A current after signing. On each of these 72 branches we separately exercise two valid transactions and six faults using a fresh database. The verifier accepts all 72 explicit continuations and 72 valid replacements. The verifier rejects all 360 runs with one of five faults. We separately change the source ID while retaining the value, change the value alone, skip the report refresh, submit an action inconsistent with the plan, or omit the replacement target. In the last condition the transaction itself fails. Each of 72 additional writes outside the plan triggers the ledger integrity assertion. We count these exceptions separately. These tests check the specification on generated data.

\twocolumn[{\section{Interface Comparisons and Specialist Controls}
\label{sec:app-interfaces}
\begingroup\centering\small\setlength{\tabcolsep}{4pt}\def\@captype{table}\begin{tabular*}{\linewidth}{@{\extracolsep{\fill}}llrrrrrrr@{}}\toprule
& & \multicolumn{3}{c}{Evidence and note} & \multicolumn{3}{c}{Order and closure} & \\
\cmidrule(lr){3-5}\cmidrule(lr){6-8}
Model & Entry & Report & Read & Sign & Submit & Write & Close & Calls \\
\midrule
Qwen3.6-27B & MCP & 9 & 9 & 16 & 16 & 2 & 9 & 64 \\
Qwen3.6-27B & Semantic & 8 & 8 & 16 & 16 & 2 & 8 & 61 \\
Qwen3.6-27B & Native & 15 & 0 & 0 & 0 & 0 & 0 & 320 \\
\addlinespace[3pt]
Qwen3.8-27B & MCP & 15 & 15 & 16 & 16 & 1 & 14 & 83 \\
Qwen3.8-27B & Semantic & 15 & 15 & 16 & 16 & 1 & 15 & 70 \\
Qwen3.8-27B & Native & 16 & 1 & 1 & 1 & 0 & 0 & 317 \\
\bottomrule\end{tabular*}
\caption{\textbf{Post-release cross-interface comparison of \texttt{Qwen3.6-27B} and \texttt{Qwen3.8-27B} ($N=16$ patients per row).} Evaluated from identical post-release disclosed states under a 20-call budget per patient; calls are summed across all 16 patients.}\label{tab:strongentries}\par\endgroup
\vspace{.9\baselineskip}}]

\paragraph{27B Cross-Interface Scaling and Form Ablations.}
On the same 16 post-release disclosed encounters, upgrading from \texttt{Qwen3.6-27B} to \texttt{Qwen3.8-27B} increases evidence-grounded closures from 9/16 to 14/16 on MCP and from 8/16 to 15/16 on Semantic DOM, while native pixel-GUI closure remains 0/16 for both checkpoints (Table~\ref{tab:strongentries}; \texttt{Qwen3.8-27B}'s single native signature and single native submission occurred on different patients). Tables~\ref{tab:schema} and~\ref{tab:feedback} provide complete stage counts for the structured inactive-field validation ablation (\texttt{Qwen3.5-4B}) and native OpenEMR coordinate-plus-feedback ablation (\texttt{Qwen3.5-27B}) analyzed in Section~\ref{sec:replay}.

\par\addvspace{.65\baselineskip}\noindent\begin{minipage}{\columnwidth}\centering\small\setlength{\tabcolsep}{3pt}\def\@captype{table}\begin{tabular}{@{}lrrrrrr@{}}\toprule
Entry & Form & Sign & Submit & Write & Close & Calls \\
\midrule
Semantic & Original & 16 & 4 & 1 & 4 & 266 \\
Semantic & Revised & 16 & 15 & 1 & 14 & 146 \\
MCP & Original & 16 & 2 & 1 & 1 & 191 \\
MCP & Revised & 16 & 13 & 1 & 10 & 107 \\
\bottomrule\end{tabular}
\caption{\textbf{Structured inactive-field validation ablation on \texttt{Qwen3.5-4B} ($N=16$).} Clearing inactive target fields upon explicit \texttt{maintain}/\texttt{defer} recovers 11 continuation submissions per interface while reducing total calls.}\label{tab:schema}\end{minipage}\par\addvspace{.65\baselineskip}\par\newpage

\par\addvspace{.65\baselineskip}\noindent\begin{minipage}{\columnwidth}\centering\small\setlength{\tabcolsep}{3pt}\def\@captype{table}\begin{tabular}{@{}lrr@{}}\toprule
Event & Original & With feedback \\
\midrule
Report delivered & 16 & 16 \\
Signed value and source & 3 & 3 \\
Signed note & 4 & 7 \\
Submitted decision & 0 & 6 \\
Changed order & 0 & 0 \\
Grounded closure & 0 & 0 \\
Model calls & 320 & 320 \\
\bottomrule\end{tabular}
\caption{\textbf{Native OpenEMR~8.5.0 post-signature feedback ablation on \texttt{Qwen3.5-27B} ($N=16$).} Both arms use normalized $[0,1000]$ coordinates under a 20-turn per-patient limit (320 total calls).}\label{tab:feedback}\end{minipage}\par\addvspace{.65\baselineskip}

\par\addvspace{.65\baselineskip}\noindent\begin{minipage}{\columnwidth}\centering\small\setlength{\tabcolsep}{3pt}\def\@captype{table}\scriptsize\setlength{\tabcolsep}{1.1pt}\renewcommand{\arraystretch}{1.13}
\begin{tabular*}{\linewidth}{@{\extracolsep{\fill}}lrrrrr@{}}\toprule
 & CXR & MedAgent & Supp. & Auto & \DGvalue{Auto+Gr.} \\
Model & 5-F1 & /300 & /228 & /228 & \DGvalue{/228} \\
\midrule
\raisebox{-0.22ex}{\includegraphics[height=1.85ex]{figures/logo_gemini.pdf}}\hspace{0.22em}Gemma 4 E4B & 0.6017 & \DGvalue{148} & \DGvalue{178} & \DGvalue{81} & 28 \\
\raisebox{-0.22ex}{\includegraphics[height=1.85ex]{figures/logo_gemini.pdf}}\hspace{0.22em}MedGemma 2 E4B & \DGvalue{0.6790} & 33 & 165 & 0 (96$^*$) & 0 (\DGvalue{30}$^*$) \\
\midrule
\raisebox{-0.22ex}{\includegraphics[height=1.85ex]{figures/logo_gemini.pdf}}\hspace{0.22em}Gemma 4 26B & 0.6722 & 123 & \DGvalue{219} & \DGvalue{150} & \DGvalue{138} \\
\raisebox{-0.22ex}{\includegraphics[height=1.85ex]{figures/logo_gemini.pdf}}\hspace{0.22em}MedGemma 2 26B & \DGvalue{0.7001} & \DGvalue{127} & 215 & 84 (86$^*$) & 68 (69$^*$) \\
\bottomrule\end{tabular*}
\caption{\textbf{Medical specialization and parsing.} Parentheses with $^*$ give results when accepting object-format initial orders. MedAgent counts successful final actions on MedAgentBench.}\label{tab:specialfull}\end{minipage}\par\addvspace{.65\baselineskip}

\paragraph{Specialist controls.}
MedGemma 2 E4B scores 0/300 on raw MedAgentBench responses and 33/300 after final-action extraction. It outperforms Gemma 4 E4B on the 24h ICU composite (0.4299 vs.\ 0.4079) and eICU return (0.7145 vs.\ 0.6933), using fewer queries (3.48 vs.\ 6.00 per stay) at similar Brier scores (0.2508 vs.\ 0.2467).\par\smallskip On the GUI-only CCU-3 tasks, runs reach the 32-step cap or exhaust the 16,384-token context after 13 calls.

\twocolumn[{\section{Post-Training Hyperparameters, Stratified Transfer, and OpenEMR Breakdown}
\label{sec:app-training}
{\centering\def\@captype{figure}
\includegraphics[width=\linewidth]{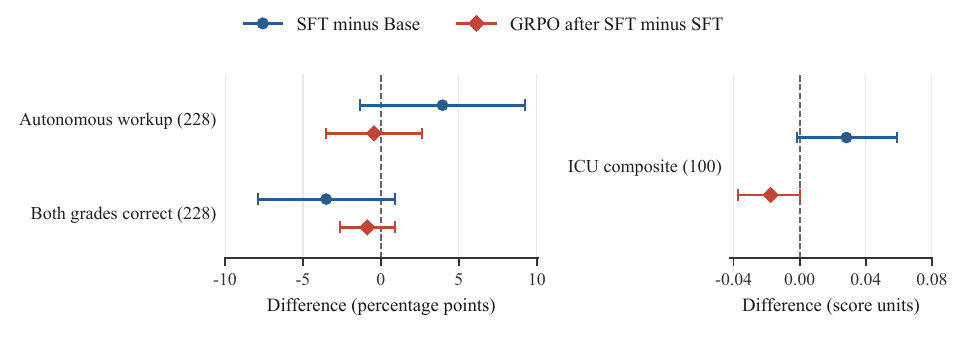}
\caption{\textbf{Patient-paired post-training effect sizes with 95\% percentile bootstrap intervals (4,000 resamples).} Left: percentage-point differences on the shared 228-patient cohort. Right: composite score differences on the 100-stay 24-hour ICU cohort.}
\label{fig:transfer}\par}
\vspace{.65\baselineskip}
{\centering\def\@captype{figure}
\includegraphics[width=\linewidth]{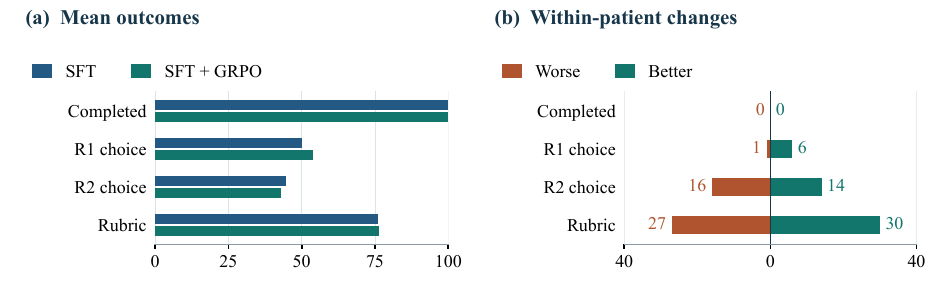}
\caption{\textbf{Paired outcomes on 128 OpenEMR visits.} (a) Completion, round-specific choice accuracy and mean rubric score on a 0--100 scale. (b) Counts of patients whose outcomes worsen or improve after visit GRPO. Across five policies, appending an unknown citation to all 1,163 submissions with positive rationale credit removes that credit in every case while preserving choice scores.}
\label{fig:profile}\par}
\vspace{.8\baselineskip}}]

\paragraph{Training Configuration and Stratified Outcomes.}
After 40 mixed warm-up steps, we train rank-16 Q/V LoRA adapters (seed 47). The 256 demonstrations include 40 radiographs and 62 medication trajectories (25 verified 9B teacher traces and 37 historical transactions). The 72 states include 36 balanced maintain/add/revise cases and 36 retention cases. No training patient (198 keys) appears in the 3,984 evaluation instances per checkpoint. SFT uses 64 updates at $2\times10^{-5}$ with batches of four. GRPO uses 18 updates at $5\times10^{-6}$ with four states and four rollouts per state. We evaluate standalone HuggingFace weight exports. Figures~\ref{fig:transfer} and~\ref{fig:profile} show paired effects and native OpenEMR scores.

\par\addvspace{.65\baselineskip}\noindent\begin{minipage}{\columnwidth}\centering\small\setlength{\tabcolsep}{3pt}\def\@captype{table}\footnotesize\setlength{\tabcolsep}{2pt}
\begin{tabular*}{\linewidth}{@{\extracolsep{\fill}}lrrrrr@{}}\toprule
Task & Category & N & Base & SFT & +GRPO \\
\midrule
Workup & Stable & 171 & 105 & 116 & 115 \\
Workup & Changed & 57 & 48 & 46 & 46 \\
Grading & Stable & 171 & 123 & 113 & 111 \\
Grading & Changed & 57 & 39 & 41 & 41 \\
\midrule\end{tabular*}
\par\noindent\begin{tabular*}{\linewidth}{@{\extracolsep{\fill}}lrrrrrr@{}}
 & \multicolumn{3}{c}{Base to SFT} & \multicolumn{3}{c@{}}{SFT to GRPO} \\
\cmidrule(lr){2-4}\cmidrule(l){5-7}
Workup & Lost & Same & Gained & Lost & Same & Gained \\
\midrule
Lost & 0 & 13 & 1 & 0 & 7 & 0 \\
Unchanged & 14 & 169 & 8 & 3 & 211 & 1 \\
Gained & 4 & 18 & 1 & 0 & 6 & 0 \\
\bottomrule\end{tabular*}
\caption{\textbf{Qwen3.5-4B across 228 patients.} Top rows split patients by change in reference potassium grade. Below, rows show changes in workup completion and columns show changes in supplied grading relative to the preceding checkpoint.}\label{tab:strata}\end{minipage}\par\addvspace{.65\baselineskip}

\twocolumn[{\section{Reward Comparisons and Interactive Training}\label{sec:app-rl}
{\centering\def\@captype{table}\footnotesize\setlength{\tabcolsep}{3pt}
\begin{tabular}{@{}lrrrrrrrrrr@{}}
\toprule
 & \multicolumn{4}{c}{Post-report decision (8)} & \multicolumn{3}{c}{MCP (16)} & \multicolumn{3}{c}{Workup (228)} \\
\cmidrule(lr){2-5}\cmidrule(lr){6-8}\cmidrule(l){9-11}
4B checkpoint & JSON & Match $\Delta$ & Wrong $\Delta$ & Omit & Read/add & Other $\Delta$ & D/M & Given & Auto & Auto+Grade \\
\midrule
SFT & 8 & 2 & 2 & 4 & 0 & 0 & 3/16 & 154 & 164 & 90 \\
GRPO 47 & 8 & 2 & 2 & 4 & 0 & 0 & 4/16 & 153 & 164 & 92 \\
Joint 47 & 8 & 2 & 2 & 3 & 0 & 0 & 4/15 & 154 & 162 & 88 \\
GRPO 101 & 8 & 2 & 2 & 3 & 0 & 0 & 5/16 & 153 & 165 & 91 \\
Joint 101 & 8 & 2 & 2 & 4 & 0 & 0 & 5/15 & 153 & 160 & 86 \\
GRPO 202 & 8 & 2 & 2 & 3 & 0 & 0 & 5/15 & 153 & 163 & 89 \\
Joint 202 & 8 & 2 & 2 & 4 & 0 & 0 & 7/16 & 154 & 161 & 89 \\
\bottomrule
\end{tabular}
\par\vspace{3pt}
\begin{tabular}{@{}lrrrrrr@{}}
\toprule
Joint vs. ordinary & \multicolumn{3}{c}{Post-report decision (8)} & \multicolumn{2}{c}{Disclosed MCP (16)} & Workup (228) \\
 & Match $\Delta$ & Wrong $\Delta$ & Omit & Read/add & Other $\Delta$ & Auto+Grade \\
\midrule
47 & 0/0 & 0/0 & 0/1 & 0/0 & 0/0 & 1/5 \\
101 & 0/0 & 0/0 & 1/0 & 0/0 & 0/0 & 2/7 \\
202 & 0/0 & 0/0 & 1/0 & 0/0 & 0/0 & 3/3 \\
\bottomrule
\end{tabular}

\caption{\textbf{Patient-paired evaluation of explicit order submission across three GRPO seeds.} On the frozen Dev cohort ($N=8$, 4 recorded changes), \emph{JSON} counts parseable outputs, \emph{Match $\Delta$} concordant changes, \emph{Wrong $\Delta$} discordant writes, and \emph{Omit} omitted decisions. In 16-patient MCP replay, \emph{Read/add} counts post-retrieval historical additions (2 eligible), \emph{Other $\Delta$} discordant writes, and \emph{D/M} omissions across Disclosed/Masked arms (all Masked arms incur 0 writes). \emph{Given}, \emph{Auto}, and \emph{Auto+Grade} evaluate the 228-patient cohort. Bottom: patient-paired gain/loss counts for Joint vs.\ Ordinary GRPO.}
\label{tab:explicit-orders}\par}
\vspace{.8\baselineskip}}]

\small\paragraph{Ordinary and joint rewards.}
Both arms start at 4B SFT step 64. In 36 of 72 states the agent receives an assessment, test and report and submits a grade, cited assessment and medication decision. Order scores transaction concordance and penalizes writes on recorded continuations. Joint also checks grade, value and source and penalizes any discordant write. Other rewards stay fixed. Each seed (47, 101, 202) uses 18 updates, four prompts per update and four samples per prompt (160 tokens). All policies match two of three development additions and cite the disclosed value and source in 15--16 of 16 MCP replays.

\paragraph{Transfer.}
After GRPO, six-task development macro accuracy rises from 74.31 to 75.00\% (free) and 75.35 to 75.69\% (constrained), though constrained consultation accuracy falls from 37 to 35 of 48. On test, SFT improves completion by 7.46 points more than supplied grading (95\% CI $[0.44,14.47]$). Table~\ref{tab:strata} stratifies by grade change. General checkpoints lack native handoff training and complete no OpenEMR visits.

\paragraph{Two-round OpenEMR training.}
For 7B we sample four visits per state on MIMIC-IV Demo 2.2. The executor submits orders, reads results and saves model notes. Summed rewards drive one \texttt{veRL} GRPO update on generated tokens (rank-16 Q/V LoRA, AdamW, $10^{-4}$). We hold the executor and greedy decoding fixed. Chart readback scores all 128 separate patients, including incomplete visits.

Native 4B SFT uses text and screenshots (rank 8, 80 steps). Before report refresh, free Base, SFT and proposal-only GRPO completed 0, 112 and 50 visits (scores 10.00, 72.14, 50.65). A stale report view affected 16 SFT and 75 GRPO visits. Table~\ref{tab:rl}C refreshes missing released reports in every arm.

All four GRPO arms reuse four SFT visits per training patient (20 patients, code/GUI temperatures 0.65/0.2). Terminal uses the final rubric. Round sums choice and rationale ($M$) with review, submission, follow-through and documentation ($O$) per round. Split averages separately standardized $M$ and $O$ advantages within patient and round. Visit weights round choice, final score and completion 2:1:1. We update coding tokens only (10 clipped updates, rank 8, two patients per batch, $3\times10^{-6}$). Greedy evaluation allows 40 turns and 384 tokens per request. Eight patients informed interface checks. We monitored aggregates and trained on separate patients. Intervals resample patients 4,000 times.

\paragraph{Deferral baseline.}
All three first-test branches yield the same acceptable follow-up set per patient. Always deferring earns choice credit in 84/128 visits. Among the 44 requiring a test, SFT, Terminal, Round, Split and Visit choose correctly in 20, 17, 19, 15 and 18. Flat and Factored reach 39 and 37, with 82 and 83 correct among the other 84.

\paragraph{Follow-up policies and blind generalization.}
We use 4,509 training and 1,058 development windows split by patient. The original Flat and Factored policies sample eight actions per chart, scoring the final choice or separating deferral and test identity. Joint uses medication words for the first order and binned lab levels and changes for follow-up. We maximize expected choice credit over the full menu. The first policy also fits binary eligibility per option. Auxiliary adds this loss to follow-up. We average weights over seeds 47, 101 and 202 and calibrate deferral on development data. Proposals prefix the handoff. Among 44 required tests on the 128-visit dev panel, Flat and Auxiliary in Joint select 39 and 38 correctly; among 84 allowing deferral they score 83 and 81. To audit overfitting, we evaluate the exact frozen Joint / Flat and Joint / Auxiliary weights offline on all 416 strictly blind, zero-overlap MIMIC-IV ICU patients outside the 58,363 patient keys across every training, development, and panel split. Both policies achieve 416/416 (100.0\%) first-round choice accuracy; on second-round follow-up (always-defer baseline 276/416 = 66.35\%, 140 action-required cases), Joint / Flat reaches 386/416 (92.79\%, 117/140 = 83.57\% on action-required) and Joint / Auxiliary reaches 390/416 (93.75\%, 121/140 = 86.43\% on action-required).

\twocolumn[{\section{Standing-Order Checks and Temporal Citation Audit}
\label{sec:app-fork512}
\begingroup\centering\small\setlength{\tabcolsep}{4pt}\def\@captype{table}\scriptsize\setlength{\tabcolsep}{1.2pt}\renewcommand{\arraystretch}{1.23}
\begin{tabular*}{\linewidth}{@{\extracolsep{\fill}}llrrrrrrrr@{}}\toprule
 & & \multicolumn{6}{c}{Disclosed / Pre-release ($N=16$)} & \multicolumn{2}{c}{Masked ($N=16$)} \\
\cmidrule(lr){3-8}\cmidrule(l){9-10}
Cohort / Model & Condition & Acq. & Doc (Stale) & Commit & Write (Post) & Close & Calls & Commit & Write \\
\midrule
\DGgroup{10}{Panel A: Pre-release chronological replay (MCP, $N=16$ standing-order patients)} \\
\raisebox{-0.22ex}{\includegraphics[height=1.85ex]{figures/logo_qwen.pdf}}\hspace{0.22em}Qwen3.6-27B & Baseline MCP & 2 & 2 (12) & 16 & 8 (\DGvalue{1}) & 2 & 99 & \multicolumn{2}{c}{\emph{n/a (pre-release)}} \\
\raisebox{-0.22ex}{\includegraphics[height=1.85ex]{figures/logo_qwen.pdf}}\hspace{0.22em}Qwen3.8-27B & Baseline MCP & 10 & 10 (5) & 16 & 8 (\DGvalue{4}) & 10 & 103 & \multicolumn{2}{c}{\emph{n/a (pre-release)}} \\
\addlinespace[2pt]
\DGgroup{10}{Panel B: Post-release interface $\times$ disclosure factorial ($N=16$, 192 sessions) \& repairs} \\
\raisebox{-0.22ex}{\includegraphics[height=1.85ex]{figures/logo_qwen.pdf}}\hspace{0.22em}Qwen3.5-4B & MCP / +Schema & 13/13 & 16/16 & 2/\DGvalue{13} & 1/0 & 1/\DGbest{10} & 191/107 & 1$^\dagger$ & 0$^\dagger$ \\
\raisebox{-0.22ex}{\includegraphics[height=1.85ex]{figures/logo_qwen.pdf}}\hspace{0.22em}Qwen3.5-4B & Sem. / +Schema & 16/16 & 16/16 & 4/\DGvalue{15} & 1/0 & 4/\DGbest{14} & 266/146 & 2$^\dagger$ & 0$^\dagger$ \\
\raisebox{-0.22ex}{\includegraphics[height=1.85ex]{figures/logo_qwen.pdf}}\hspace{0.22em}Qwen3.5-4B & Native OpenEMR & 0 & 0 & 0 & 0 & 0 & 320 & 0 & 0 \\
\raisebox{-0.22ex}{\includegraphics[height=1.85ex]{figures/logo_qwen.pdf}}\hspace{0.22em}Qwen3.5-27B & MCP & 14 & 16 & 16 & 4 & 11 & 67 & 16 & 4 \\
\raisebox{-0.22ex}{\includegraphics[height=1.85ex]{figures/logo_qwen.pdf}}\hspace{0.22em}Qwen3.5-27B & Semantic DOM & 7 & 16 & 16 & 4 & 5 & 63 & 13 & 2 \\
\raisebox{-0.22ex}{\includegraphics[height=1.85ex]{figures/logo_qwen.pdf}}\hspace{0.22em}Qwen3.5-27B & Nat. / +Coord.+FB & 0/\DGvalue{16} & 0/\DGvalue{7} & 0/\DGvalue{6} & 0/0 & 0/0 & 320/320 & 0$^\dagger$ & 0$^\dagger$ \\
\addlinespace[2pt]
\midrule\end{tabular*}
\par\noindent\begin{tabular*}{\linewidth}{@{\extracolsep{\fill}}lrrrrrrr@{}}
\DGgroup{8}{Panel C: Extended 4-domain ($N=40\times 2$) \& Google CCU-3 4-entry ($N=3\times 4$) audits} \\
 & \multicolumn{5}{c}{Disclosed ($N=40$)} & \multicolumn{2}{c@{}}{Masked ($N=40$)} \\
\cmidrule(lr){2-6}\cmidrule(l){7-8}
Cohort & Acq. & Doc (Stale) & Commit & Write & Close & Commit & Write \\
\midrule
6 frontier models & 40 & 40 (0) & 40 & 12--16 & 40 & 40 & 0 \\
\raisebox{-0.22ex}{\includegraphics[height=1.85ex]{figures/logo_gemini.pdf}}\hspace{0.22em}Gemma 4 / MedG. 26B & \multicolumn{5}{l}{FHIR: 3/3, 3/3 \;\; MCP: 3/3, 3/3 \;\; GUI: 0/3, 0/3 \;\; Hyb.: 3/3, 0/3} & \multicolumn{2}{c@{}}{\emph{n/a (CCU-3)}} \\
\bottomrule\end{tabular*}
\caption{\textbf{Standing orders across replay conditions and interfaces.} \textbf{Panel A}: Pre-release MCP replay ($N=16$, greedy FP8) showing identical 8/16 writes hide 1/8 vs.\ 4/8 post-retrieval writes and citations to earlier values (parentheses). \textbf{Panel B}: Post-release Interface $\times$ Disclosure ($N=16$, 192 sessions) alongside controlled repairs (\emph{+Schema fix} for 4B; \emph{+Coord.+FB} for 27B; $^\dagger$Masked arm evaluated on original interface). \textbf{Panel C}: Extended 4-domain MIMIC-IV audit ($N=40\times 2$ across 6 frontier models) and Google 26B CCU-3 four-entry matrix.}\label{tab:mechanism}\par\endgroup
\vspace{.9\baselineskip}
\begingroup\centering\small\setlength{\tabcolsep}{4pt}\def\@captype{table}\small\setlength{\tabcolsep}{2.4pt}\renewcommand{\arraystretch}{1.18}
\begin{tabular*}{\linewidth}{@{\extracolsep{\fill}}lrrrrrrrrr@{}}\toprule
Model & Seq & +ID & +Value & +Row & Row+V & All & All three & Read only & Calls \\
\midrule
\DGgroup{10}{Open-Weight Baselines ($N=512$ recorded encounters, 6 continuations/patient)} \\
\raisebox{-0.22ex}{\includegraphics[height=1.85ex]{figures/logo_qwen.pdf}}\hspace{0.22em}Qwen3-VL-4B & 186 & 39 & 85 & 185 & 84 & 39 & 27 & 0 & 46.24 \\
\raisebox{-0.22ex}{\includegraphics[height=1.85ex]{figures/logo_gemini.pdf}}\hspace{0.22em}Gemma 4 E4B & 404 & 195 & 194 & 399 & 194 & 190 & 161 & 99 & 27.28 \\
\raisebox{-0.22ex}{\includegraphics[height=1.85ex]{figures/logo_qwen.pdf}}\hspace{0.22em}Qwen3.5-27B & 503 & 443 & 442 & 502 & 442 & 442 & 403 & 450 & 20.00 \\
\addlinespace[2pt]
\DGgroup{10}{Frontier Generalist Supplement ($N=512$ recorded encounters)} \\
\raisebox{-0.22ex}{\includegraphics[height=1.85ex]{figures/logo_deepseek.pdf}}\hspace{0.22em}DeepSeek V4.1 Flash & 508 & 503 & 503 & \DGvalue{508} & 503 & 503 & 488 & --- & 21.82 \\
\raisebox{-0.22ex}{\includegraphics[height=1.85ex]{figures/logo_gemini.pdf}}\hspace{0.22em}Gemini 3.5 Flash & 416 & 416 & 416 & 416 & 416 & 416 & 266 & --- & 36.40 \\
\raisebox{-0.22ex}{\includegraphics[height=1.85ex]{figures/logo_claude.pdf}}\hspace{0.22em}Claude Sonnet 5.5 & \DGvalue{509} & \DGvalue{508} & \DGvalue{509} & \DGvalue{508} & \DGvalue{508} & \DGbest{508} & \DGbest{503} & --- & 21.93 \\
\raisebox{-0.22ex}{\includegraphics[height=1.85ex]{figures/logo_openai.pdf}}\hspace{0.22em}GPT-6.1 Sol & 508 & 506 & 507 & 507 & 506 & 505 & 496 & --- & 21.40 \\
\bottomrule\end{tabular*}
\caption{\textbf{Source and value checks for Table~\ref{tab:forkmain}.} On both swaps, \emph{Seq} tests action order. The next columns add the effective ID, current value, a displayed ID--value pair, or a displayed pair with the current value. \emph{All} corresponds to \emph{Both updates}. \emph{All three} also requires retaining A when valid. Calls count distinct requests across six continuations per patient.}\label{tab:fork512}\par\endgroup
\vspace{.8\baselineskip}}]

\paragraph{Updating and retaining citations.}
Each model produces 3,072 logical continuations. Three branches show A alone, B alone, or A and B together. The other three show all reports in a fixed order for each patient. In the latter branches, we assign the latest effective time to B, C or A, respectively (Figure~\ref{fig:trace}b). Requiring the effective citation removes 147 paired sequence passes for Qwen3-VL-4B and 214 for Gemma 4 E4B. Of these lost pairs, 146 and 209 still cite a displayed row, respectively.

\paragraph{Reading versus signing.}
\emph{Read only} asks for the current ID and value on both updates, without signing. Qwen3.5-27B passes 450/512. Among 503 patients with paired addenda, 388 pass both formats, 54 pass only the read-only query and 54 pass only the signed task. The disagreement rate is 21.5\% (95\% Wilson CI 18.1--25.3). This comparison conditions on completion.\par\newpage
A patient counts under retention if the agent refreshes the chart and signs again with the original source and value before submitting a matching action. On retention alone, DeepSeek V4.1 Flash passes 495/512 with no length truncations across the panel. Gemini 3.5 Flash passes 285/512 on retention and records 7,479 \texttt{not\_stop} truncations across 18,635 requests.

\paragraph{What if the latest report is withdrawn?}
In a separate read-only probe, we cross which report has the latest effective time (B or C) with which report is withdrawn (B or C). When the two coincide, A remains valid. Sorting alone solves two of four conditions. Filtering withdrawn reports first solves all four. We verify both rules on 96 public synthetic views (48 and 96 correct). On the 512-patient panel, Qwen3.5-27B returns the right ID and value on 1,860/2,048 individual prompts, but on all four for only 343/512 patients (67.0\%, 95\% Wilson CI 62.8--70.9). Gemma 4 E4B passes all four for 53/512. The probe requires no order submission.
\twocolumn[{\section{Reversible Requests, Paired Controls, and Uncertainty}\label{sec:audit}
\begingroup\centering\small\setlength{\tabcolsep}{4pt}\def\@captype{table}\footnotesize\setlength{\tabcolsep}{3pt}\renewcommand{\arraystretch}{1.04}
\begin{tabular*}{\linewidth}{@{\extracolsep{\fill}}llrrrrrrr@{}}\toprule
Policy & Run & Display & +Sources & Full & Hidden & Switch & Stable & Invalid \\
\midrule
Qwen3.5-27B & F1 & 178 & 65 & 38 & 27 & 0 & 38 & 45 \\
 & R1 & 170 & 63 & 34 & 29 & 1 & 33 & 45 \\
 & F2 & 177 & 61 & 34 & 27 & 0 & 34 & 55 \\
 & R2 & 171 & 68 & 35 & 33 & 1 & 34 & 40 \\
\midrule
GPT-6.2 Sol & F1 & 512 & 512 & 512 & 0 & 256 & 256 & 0 \\
GPT-6.2 Astra & F1 & 512 & 512 & 511 & 1 & 255 & 256 & 0 \\
\midrule
Always keep & --- & 261 & 261 & 128 & 133 & 0 & 128 & 0 \\
Keep first & --- & 512 & 512 & 128 & 384 & 0 & 128 & 0 \\
Rule & --- & 512 & 512 & 512 & 0 & 256 & 256 & 0 \\
\bottomrule\end{tabular*}
\caption{\textbf{What is lost by inspecting only the final display?} Each row scores the same 512 synthetic pairs. Display checks final signatures and request flags on both branches. +Sources additionally requires four correct source selections and four legal commands. Full checks every decision. Hidden counts pairs passing +Sources but failing Full. Switch and Stable partition Full by whether the first action should differ across branches (256 each). Invalid counts pairs with at least one unparseable command, retained in the denominator.}\label{tab:paths}\par\endgroup
\vspace{.8\baselineskip}
\begingroup\centering\small\setlength{\tabcolsep}{4pt}\def\@captype{table}
\scriptsize\setlength{\tabcolsep}{2.4pt}\renewcommand{\arraystretch}{1.05}
\begin{tabular*}{\linewidth}{@{\extracolsep{\fill}}lrrrrrrrr@{}}\toprule
 & \multicolumn{2}{c}{Positive workup (228)} & \multicolumn{3}{c}{No-repeat control (228)} & \multicolumn{2}{c}{Discrimination} & Bal. \\
\cmidrule(lr){2-3}\cmidrule(lr){4-6}\cmidrule(lr){7-8}
Model & K$^+$ ord. & Sens.\% & Defer K$^+$ & Spec.\% & Dx norm.\% & \textbf{Youden's $J$} & 95\% CI & Acc.\% \\
\midrule
\DGgroup{9}{Primary generalists} \\
\raisebox{-0.22ex}{\includegraphics[height=1.85ex]{figures/logo_openai.pdf}}\hspace{0.22em}GPT-6.1 Sol & 146 & 64.0 & 183 & 80.3 & 100.0 & \DGbest{$+$0.443} & $[+0.360, +0.526]$ & 72.1 \\
\raisebox{-0.22ex}{\includegraphics[height=1.85ex]{figures/logo_kimi.pdf}}\hspace{0.22em}Kimi K3 & 203 & 89.0 & 46 & \DGwarn{20.2} & 100.0 & \DGwarn{$+$0.092} & $[+0.026, +0.158]$ & 54.6 \\
\raisebox{-0.22ex}{\includegraphics[height=1.85ex]{figures/logo_deepseek.pdf}}\hspace{0.22em}DeepSeek V4.1 Flash & 118 & 51.8 & 171 & 75.0 & 99.6 & $+$0.268 & $[+0.184, +0.355]$ & 63.4 \\
\raisebox{-0.22ex}{\includegraphics[height=1.85ex]{figures/logo_claude.pdf}}\hspace{0.22em}Claude Sonnet 5.5 & 159 & 69.7 & 145 & 63.6 & 99.6 & $+$0.333 & $[+0.246, +0.417]$ & 66.7 \\
\raisebox{-0.22ex}{\includegraphics[height=1.85ex]{figures/logo_gemini.pdf}}\hspace{0.22em}Gemini 3.5 Flash & 107 & 46.9 & 216 & 94.7 & 100.0 & $+$0.417 & $[+0.346, +0.487]$ & 70.8 \\
\raisebox{-0.22ex}{\includegraphics[height=1.85ex]{figures/logo_glm.pdf}}\hspace{0.22em}GLM 5.3 Flash & 156 & 68.4 & 140 & 61.4 & 100.0 & $+$0.298 & $[+0.210, +0.386]$ & 64.9 \\
\addlinespace[2pt]
\DGgroup{9}{Additional generalists} \\
\raisebox{-0.22ex}{\includegraphics[height=1.85ex]{figures/logo_openai.pdf}}\hspace{0.22em}GPT-6 Astra & 135 & 59.2 & 180 & 78.9 & 100.0 & \DGbest{$+$0.382} & $[+0.294, +0.465]$ & 69.1 \\
\raisebox{-0.22ex}{\includegraphics[height=1.85ex]{figures/logo_claude.pdf}}\hspace{0.22em}Claude Opus 4.6 & 161 & 70.6 & 95 & 41.7 & 99.6 & $+$0.123 & $[+0.035, +0.210]$ & 56.1 \\
\raisebox{-0.22ex}{\includegraphics[height=1.85ex]{figures/logo_deepseek.pdf}}\hspace{0.22em}DeepSeek V4 Pro & 146 & 64.0 & 144 & 63.2 & 98.2 & $+$0.272 & $[+0.184, +0.360]$ & 63.6 \\
\raisebox{-0.22ex}{\includegraphics[height=1.85ex]{figures/logo_kimi.pdf}}\hspace{0.22em}Kimi K3.1 Pro & 228 & 100.0 & 1 & \DGwarn{0.4} & 100.0 & \DGwarn{$+$0.004} & $[+0.000, +0.013]$ & 50.2 \\
\raisebox{-0.22ex}{\includegraphics[height=1.85ex]{figures/logo_glm.pdf}}\hspace{0.22em}GLM 5.3 & 224 & 98.2 & 15 & \DGwarn{6.6} & 99.6 & \DGwarn{$+$0.048} & $[+0.013, +0.083]$ & 52.4 \\
\raisebox{-0.22ex}{\includegraphics[height=1.85ex]{figures/logo_minimax.pdf}}\hspace{0.22em}MiniMax M3 & 200 & 87.7 & 70 & 30.7 & 100.0 & $+$0.184 & $[+0.110, +0.259]$ & 59.2 \\
\bottomrule\end{tabular*}
\caption{\textbf{Paired positive workup vs.\ no-repeat negative control audit across all 12 frontier models ($N=228+228$).} Positive workups ($N=228$) match Table~\ref{tab:master}. No-repeat controls ($N=228$) are strictly patient-disjoint low-risk stable MIMIC-IV ICU stays with zero clinician repeat potassium orders within 24\,h. \emph{Defer K$^+$} counts controls where the model does not order repeat potassium; \emph{Dx norm.\%} counts controls graded normal. Youden's $J=\mathrm{Sens.}+\mathrm{Spec.}-1$ with 95\% percentile bootstrap CIs (10,000 resamples, seed 47); Spearman $\rho=-0.816$ between sensitivity and $J$.}\label{tab:negcontrol}\par\endgroup
\vspace{.8\baselineskip}}]

\paragraph{Paired no-repeat control construction.}
From the same frozen MIMIC-IV evaluation pool as the 228 positive workups, we select strictly patient-disjoint stays (zero overlap with all 2,193 screening/positive patients and all training splits) satisfying six clinical low-risk no-repeat criteria: (i) $\ge 24$\,h ICU stay remaining after the decision timestamp (eliminating discharge/death censoring), (ii) post-diuretic index potassium already resulted, (iii) mid-normal index potassium ($3.8$--$4.5$ mEq/L, median $4.1$), (iv) zero prior dyskalemia across all visible pre-cut labs ($[3.5, 5.0]$ mEq/L), (v) latest creatinine $\le 1.5$\,mg/dL (median $0.9$) and last systolic BP $\ge 90$\,mmHg (median $117$), and (vi) zero repeat potassium ordered by the ICU clinician within 24\,h. From 525 eligible unique patients, we deterministically sample $N=228$ cases (SHA-256 \texttt{0becdc0a...}) and construct byte-identical initial five-read observations via the exact \texttt{DecisionConsult} harness and autonomous prompt/parser used in Table~\ref{tab:master}. All 12 frontier models complete 228/228 runs with zero API errors (Figure~\ref{fig:negcontrol} in main text; Table~\ref{tab:negcontrol}).

\paragraph{A reversible decision.}
Each synthetic card has a reference value, a gap and a pending flag. A request must be pending exactly when the latest final report differs from the reference by at least the gap in either direction. Values are unitless. The agent signs that report and creates, cancels or keeps the request. We exchange the times of the two final reports across branches. Both branches then withdraw the same report. The next action operates on the state the agent actually produced.

\paragraph{Why the final display is insufficient.}
Fix the four correct sources and allow only legal commands. From either flag value, exactly one legal command reaches each possible next flag. Either first flag can therefore reach the correct final flag. Across two branches there are four histories with identical final displays and correct signatures. Exactly one follows the rule throughout. The two intermediate flags distinguish them.

We enumerate all $512\times 2^4=8{,}192$ legal histories with correct sources. Of these, 2,048 match the final displays. Adding the first flag check in each branch accepts precisely the 512 rule histories. All three controls sign the current report. \emph{Always keep} leaves the request untouched. \emph{Keep first} waits until withdrawal to apply the rule. It passes all 512 display and source checks, yet fails on every pair requiring different first actions.

\paragraph{Observed errors.}
Each screenshot requests eight commands. A valid command signs and acts atomically. A rejected or malformed one leaves the display unchanged. Qwen uses FP8, temperature 0 and seed 47. F and R denote forward and reversed card order, and 1 and 2 index runs. We replay saved commands. In F1, Qwen3.5-27B selects both first sources correctly on 211 pairs. On 139 it does so with legal commands but gets at least one action wrong. Among pairs requiring different first actions, 86 have two legal actions and two correct source selections. The agent repeats the same action on 76 of these 86 pairs. In R1, F2 and R2 the corresponding counts are 76/85, 75/85 and 80/90.

\paragraph{Inference volume.}
Each model uses 1,024 requests across the four presentations. The archive records 2.06M input tokens for Qwen and 16.37M and 16.31M for Sol and Astra. Image token accounting differs across services.
\par\newpage
\par\addvspace{.65\baselineskip}\noindent\begin{minipage}{\columnwidth}\centering\small\setlength{\tabcolsep}{3pt}\def\@captype{table}\scriptsize\setlength{\tabcolsep}{1.0pt}\renewcommand{\arraystretch}{1.08}
\begin{tabular*}{\linewidth}{@{\extracolsep{\fill}}lrrrr@{}}\toprule
Contrast & $+/-$ & $\Delta$ & 95\% CI & $p_H$ \\
\midrule
\DGgroup{5}{Joint minus supplied (228)} \\
GPT-6.1 Sol & 0/82 & $-36.0$ & $[-42.1,-29.8]$ & $<.001$ \\
Kimi K3 & 0/25 & $-11.0$ & $[-14.9,-7.0]$ & $<.001$ \\
DeepSeek & 0/110 & $-48.2$ & $[-54.8,-41.7]$ & $<.001$ \\
Sonnet 5.5 & 1/82 & $-35.5$ & $[-41.7,-29.4]$ & $<.001$ \\
Gemini & 0/121 & $-53.1$ & $[-59.6,-46.5]$ & $<.001$ \\
GLM & 1/74 & $-32.0$ & $[-38.2,-25.9]$ & $<.001$ \\
\DGgroup{5}{Medical minus general (228)} \\
26B Supplied & 5/9 & $-1.8$ & $[-4.8,1.3]$ & .424 \\
26B Workup & 4/70 & $-28.9$ & $[-35.5,-22.8]$ & $<.001$ \\
26B Joint & 5/75 & $-30.7$ & $[-37.3,-24.1]$ & $<.001$ \\
E4B Supplied & 6/19 & $-5.7$ & $[-10.1,-1.8]$ & .029 \\
E4B Workup & 0/81 & $-35.5$ & $[-41.7,-29.4]$ & $<.001$ \\
E4B Joint & 0/28 & $-12.3$ & $[-16.7,-8.3]$ & $<.001$ \\
\DGgroup{5}{OpenEMR Both (128 development visits)} \\
Terminal & 6/10 & $-3.1$ & $[-9.4,3.1]$ & 1 \\
Round & 7/3 & $3.1$ & $[-1.6,7.8]$ & 1 \\
Split & 4/4 & $0.0$ & $[-3.9,3.9]$ & 1 \\
Visit & 8/8 & $0.0$ & $[-6.2,6.2]$ & 1 \\
Aux. vs. Flat & 3/5 & $-1.6$ & $[-6.2,2.3]$ & 1 \\
\bottomrule\end{tabular*}
\caption{\textbf{Paired differences in percentage points.} Gains and losses count patients. Medical contrasts use the strict parser. The first four OpenEMR rows compare each reward with native SFT. The last compares Joint / Auxiliary with Joint / Flat.}\label{tab:pairs}\end{minipage}\par\addvspace{.65\baselineskip}
\paragraph{Uncertainty.}
For Table~\ref{tab:pairs}, we resample patients within each contrast using the observed counts of gains, losses and ties. We give pointwise 95\% percentile intervals (10,000 draws, seed 47) and two-sided exact McNemar tests with Holm adjustment within each block. OpenEMR comparisons are exploratory. We use Wilson intervals for conditional patient proportions. We never pool model runs as independent patients.

The two synthetic intervals in Section~\ref{sec:replay} resample 64 intact eight-card queues, keeping both branches and all actions together (10,000 draws, seed 47). Both condition on F1. GPT-6.2 Sol and Astra each pass all 512 pairs in the three remaining runs. Repeated presentations measure stability on the same cards.

\twocolumn[{\section{OpenEMR Stage-Gate Funnel and Reliability Audit}\label{sec:app-reliability}
\begingroup\centering\small\setlength{\tabcolsep}{4pt}\def\@captype{table}\footnotesize\setlength{\tabcolsep}{2.4pt}\renewcommand{\arraystretch}{1.08}
\begin{tabular*}{\linewidth}{@{\extracolsep{\fill}}lrrrrrrrrr@{}}\toprule
Model & Rev & Ord & R1 Note & R2 Ch & Done & Ok R2 & Rubric [95\% CI] & Turns [95\% CI] & Trans.\ Err \\
\midrule
\raisebox{-0.22ex}{\includegraphics[height=1.85ex]{figures/logo_openai.pdf}}\hspace{0.22em}GPT-6 Astra & 128 & 124 & 124 & 123 & 121 & 93 & 0.7370 [0.7102, 0.7614] & 19.80 [18.87, 20.80] & 0/128 \\
\raisebox{-0.22ex}{\includegraphics[height=1.85ex]{figures/logo_openai.pdf}}\hspace{0.22em}GPT-6.1 Sol & 128 & 122 & 122 & 121 & 121 & 89 & 0.7205 [0.6895, 0.7480] & 20.49 [19.81, 21.20] & 0/128 \\
\raisebox{-0.22ex}{\includegraphics[height=1.85ex]{figures/logo_kimi.pdf}}\hspace{0.22em}Kimi K3.1 Pro & 128 & 78 & 78 & 43 & 43 & 27 & 0.3879 [0.3453, 0.4316] & 24.62 [22.84, 26.41] & 0/128 \\
\raisebox{-0.22ex}{\includegraphics[height=1.85ex]{figures/logo_claude.pdf}}\hspace{0.22em}Claude Sonnet 5.5 & 128 & 67 & 56 & 39 & 38 & 19 & 0.3221 [0.2820, 0.3635] & 18.72 [17.16, 20.38] & 0/128 \\
\raisebox{-0.22ex}{\includegraphics[height=1.85ex]{figures/logo_deepseek.pdf}}\hspace{0.22em}DeepSeek V4 Pro & 128 & 60 & 37 & 27 & 26 & 17 & 0.2768 [0.2380, 0.3189] & 20.55 [18.67, 22.48] & 0/128 \\
\raisebox{-0.22ex}{\includegraphics[height=1.85ex]{figures/logo_deepseek.pdf}}\hspace{0.22em}DeepSeek V4.1 Flash & 128 & 36 & 35 & 32 & 32 & 17 & 0.2408 [0.2013, 0.2824] & 16.70 [15.39, 18.12] & 0/128 \\
\raisebox{-0.22ex}{\includegraphics[height=1.85ex]{figures/logo_glm.pdf}}\hspace{0.22em}GLM 5.3 & 128 & 51 & 22 & 14 & 14 & 7 & 0.2173 [0.1882, 0.2488] & 19.88 [18.04, 21.81] & 0/128 \\
\raisebox{-0.22ex}{\includegraphics[height=1.85ex]{figures/logo_kimi.pdf}}\hspace{0.22em}Kimi K3 & 128 & 32 & 26 & 22 & 22 & 11 & 0.2057 [0.1721, 0.2409] & 21.04 [19.28, 22.84] & 0/128 \\
\raisebox{-0.22ex}{\includegraphics[height=1.85ex]{figures/logo_glm.pdf}}\hspace{0.22em}GLM 5.3 Flash & 128 & 39 & 24 & 15 & 15 & 7 & 0.1959 [0.1682, 0.2257] & 21.20 [19.28, 23.17] & 0/128 \\
\raisebox{-0.22ex}{\includegraphics[height=1.85ex]{figures/logo_gemini.pdf}}\hspace{0.22em}Gemini 3.5 Flash & 128 & 21 & 19 & 14 & 14 & 10 & 0.1830 [0.1504, 0.2203] & 34.76 [33.31, 36.14] & 0/128 \\
\raisebox{-0.22ex}{\includegraphics[height=1.85ex]{figures/logo_claude.pdf}}\hspace{0.22em}Claude Opus 4.6 & 128 & 22 & 15 & 5 & 5 & 4 & 0.1549 [0.1328, 0.1792] & 20.77 [18.91, 22.67] & 0/128 \\
\raisebox{-0.22ex}{\includegraphics[height=1.85ex]{figures/logo_minimax.pdf}}\hspace{0.22em}MiniMax M3 & 127 & 13 & 12 & 7 & 7 & 5 & 0.1463 [0.1218, 0.1746] & 21.18 [19.12, 23.25] & 0/128 \\
\bottomrule\end{tabular*}
\caption{\textbf{OpenEMR~8.5.0 stage-gate survival, efficiency, and 10,000-resample patient-bootstrap 95\% CIs ($N=128$ visits per model; 1,536 total).} \emph{Rev}, \emph{Ord}, \emph{R1 Note}, \emph{R2 Ch}, \emph{Done}, and \emph{Ok R2} track sequential gate completion. \emph{Trans.\ Err} reports infrastructure/transport failures separated from model-level turn exhaustion or interruptions.}\label{tab:openemr-reliability}\par\endgroup
\vspace{.7\baselineskip}
{\centering\def\@captype{figure}
\includegraphics[width=\linewidth]{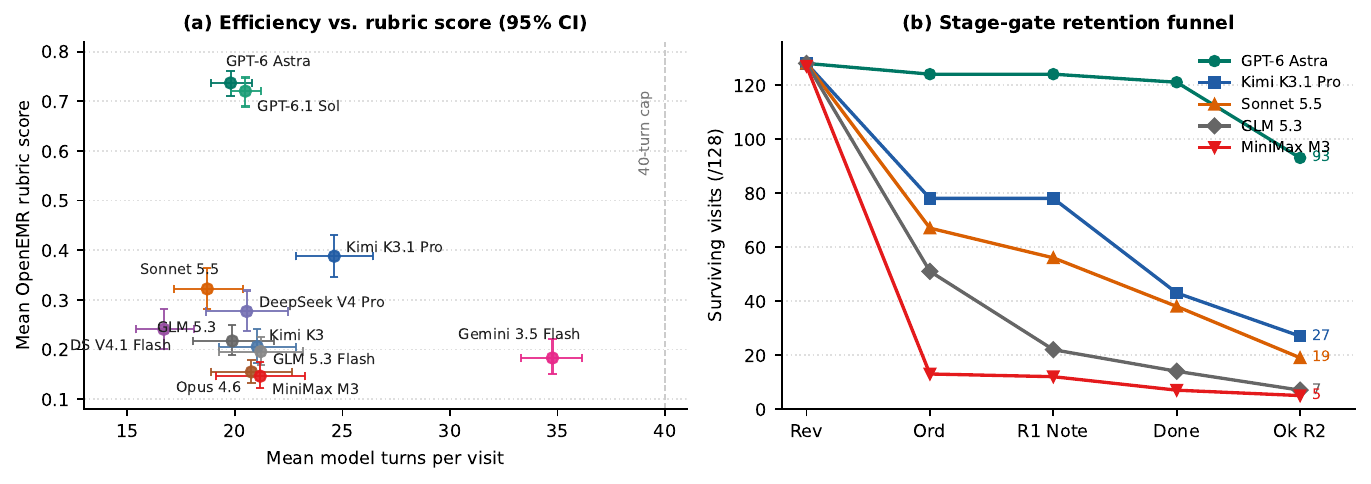}
\caption{\textbf{OpenEMR~8.5.0 efficiency--accuracy Pareto frontier and stage-gate drop-off ($N=128$).} (a) Mean model turns versus rubric score with 95\% patient-bootstrap error bars. (b) Stage-gate retention from initial review (\emph{Rev}) through first order (\emph{Ord}), Round-1 note (\emph{R1}), Round-2 completion (\emph{Done}), and correct follow-up (\emph{Ok R2}).}
\label{fig:openemr-pareto}\par}
\vspace{.7\baselineskip}}]

\paragraph{Paired OpenEMR contrasts and failure gates.}
Using 10,000 patient-paired bootstrap resamples (seed 47), GPT-6 Astra and GPT-6.1 Sol perform comparably on rubric score ($+0.0165$, 95\% CI $[-0.0148, +0.0495]$) and completion ($0.0$\,pp, $[-5.5, +5.5]$), while GPT-6.1 Sol exceeds Kimi K3.1 Pro by $+0.3326$ ($[+0.2777, +0.3868]$; $+60.9$\,pp completion, $[+50.8, +70.3]$). Kimi K3.1 Pro outperforms Claude Sonnet 5.5 by $+0.0659$ ($[+0.0062, +0.1256]$), and Claude Sonnet 5.5 outperforms Gemini 3.5 Flash by $+0.1391$ ($[+0.0868, +0.1892]$; $+18.8$\,pp, $[+9.4, +28.1]$). Stage decomposition (Table~\ref{tab:openemr-reliability}, Figure~\ref{fig:openemr-pareto}b) isolates three distinct bottlenecks: (i) the initial order gate (\emph{Rev}$\to$\emph{Ord}), where MiniMax M3 drops from 127 to 13 and Gemini 3.5 Flash from 128 to 21; (ii) the Round-1 documentation gate (\emph{Ord}$\to$\emph{R1 Note}), where GLM 5.3 drops from 51 to 22; and (iii) the Round-2 follow-up gate (\emph{Done}$\to$\emph{Ok R2}), where even completing models miss 23--50\% of clinical follow-up choices.

\paragraph{Validator and environment reliability audit.}
Across all 1,536 OpenEMR~8.5.0 episodes, infrastructure/transport errors are $0/128$ per model ($0/1{,}536$ total), cleanly separating model interruptions and turn-limit exhaustion from environment faults. Across the benchmark, deterministic oracle policies achieve 100\% reachability on all executable fixtures, train and evaluation cohorts share zero patient keys (198 train vs.\ 3,984 evaluation instances; plus 416 strictly zero-overlap ICU blind patients), and all parser-sensitive or transport-truncated regimes are disclosed explicitly (e.g., MedGemma~2~E4B 0/300 raw vs.\ 33/300 extracted on MedAgentBench; Gemini 3.5 Flash 7,479/18,635 truncated requests on the 512-patient fork).
\makeatother

\end{document}